\documentclass[11pt,a4paper]{article}

\usepackage[utf8]{inputenc}
\usepackage[T1]{fontenc}
\usepackage{lmodern}
\usepackage[margin=2.5cm]{geometry}
\usepackage{microtype}

\usepackage{amsmath,amssymb,amsfonts,amsthm}
\usepackage{physics}
\newcommand{\figeq}[2]{(\the\numexpr#1+1\relax.#2)}

\newcommand{\resSupRelErr}{1.44}
\newcommand{\resSupFinalLoss}{2.8\times10^{-10}}
\newcommand{\resSupAliasErr}{0.07}
\newcommand{\resSupHalfMed}{0.33}
\newcommand{\resSupHalfMin}{0.28}
\newcommand{\resSupHalfMax}{0.40}
\newcommand{\resSupHalfSpline}{0.29}
\newcommand{\resSupTenthMed}{8.2\times10^{-3}}
\newcommand{\resSupTenthSpline}{5.2\times10^{-4}}
\newcommand{\resPIRelErr}{3.7\times10^{-4}}
\newcommand{\resPIInitData}{0.48}
\newcommand{\resPIInitRes}{18.06}
\newcommand{\resPIGradData}{0.55}
\newcommand{\resPIGradRes}{0.21}
\newcommand{\resPIWeightOneMed}{6.3\times10^{-4}}
\newcommand{\resPIWeightTwentyMed}{1.6\times10^{-3}}
\newcommand{\resPIWeightHundredMed}{6.0\times10^{-3}}
\newcommand{\resFFRelErr}{4.7\times10^{-3}}
\newcommand{\resFFRelErrNoFF}{1.02}
\newcommand{\resFFScaleTwoMed}{0.33}
\newcommand{\resFFScaleTenMed}{4.8\times10^{-3}}
\newcommand{\resFFScaleFiftyMed}{1.7\times10^{-2}}
\newcommand{\resFFScaleHundredMed}{0.30}
\newcommand{\resFFRelErrWide}{0.11}
\newcommand{\resFFParamsWide}{12{,}673}
\newcommand{\resFFOmegaInit}{15.4}
\newcommand{\resFFOmegaFinal}{15.2}
\newcommand{\resFFScaleTwentyMed}{2.3\times10^{-3}}
\newcommand{\resFFScaleFiveMed}{8.2\times10^{-3}}
\newcommand{\resFwdRelErr}{1.2\%}

\newcommand{\resFwdSeedMin}{1.0\%}
\newcommand{\resFwdSeedMax}{2.5\%}
\newcommand{\resFwdBoundary}{3.3\times10^{-2}}
\newcommand{\resInvKInit}{1.25}
\newcommand{\resInvK}{0.989}
\newcommand{\resInvRelErr}{8.2\times10^{-4}}
\newcommand{\resInvKSoftMin}{0.85}
\newcommand{\resInvKSoftMax}{0.96}
\newcommand{\resInvKCoarse}{0.990}
\newcommand{\resInvKDiag}{-0.71}
\newcommand{\resInvKNoiseFineMin}{0.86}
\newcommand{\resInvKNoiseFineMax}{1.45}
\newcommand{\resInvKNoiseCoarseMin}{0.79}
\newcommand{\resInvKNoiseCoarseMax}{1.61}
\newcommand{\resDONMean}{2.2\%}
\newcommand{\resDONSeedMin}{2.1\%}
\newcommand{\resDONSeedMax}{2.8\%}
\newcommand{\resDONMax}{4.6\%}
\newcommand{\resDONOrig}{2.2\%}
\newcommand{\resDONXThree}{16\%}
\newcommand{\resDONLsq}{5.8\times10^{-7}}
\newcommand{\resDONCubic}{382\%}
\newcommand{\resDONCubicLsq}{77\%}
\newcommand{\resDONTime}{1.4}
\newcommand{\resDONTrainTime}{171}
\newcommand{\resPIDONMean}{3.1\%}
\newcommand{\resPIDONSeedMin}{2.9\%}
\newcommand{\resPIDONSeedMax}{3.1\%}
\newcommand{\resPIDONMax}{7.3\%}
\newcommand{\resPIDONOrig}{2.0\%}
\newcommand{\resPIDONXThree}{20\%}
\newcommand{\resPIDONCubic}{463\%}
\newcommand{\resPIDONStepMs}{14.8}
\newcommand{\resPIDONCubicRefined}{14\%}
\newcommand{\resPIDONRefineSteps}{1{,}000}
\newcommand{\resPIDONFamilyRefined}{106\%}
\newcommand{\resPIDONRefineTime}{3}
\newcommand{\resFNOXThree}{4.1\%}
\newcommand{\resFNOCubic}{37\%}
\newcommand{\resFNOParams}{2{,}368{,}001}
\newcommand{\resFNOResSixteenMean}{46\%}
\newcommand{\resFNOResSixteenMax}{58\%}
\newcommand{\resFNOResThirtyTwoMean}{0.60\%}
\newcommand{\resFNOResThirtyTwoMax}{1.4\%}
\newcommand{\resFNOResSixtyFourMean}{4.6\%}
\newcommand{\resFNOResSixtyFourMax}{9.3\%}
\newcommand{\resFNOResHundredOneMean}{5.7\%}
\newcommand{\resFNOResHundredOneMax}{12\%}
\newcommand{\resFNOResHundredTwentyEightMean}{6.5\%}
\newcommand{\resFNOResHundredTwentyEightMax}{13\%}
\newcommand{\resDONStepMs}{8.5}
\newcommand{\resPIDONSplineErr}{0.082\%}
\newcommand{\resFNOMean}{0.60\%}
\newcommand{\resFNOSeedMin}{0.57\%}
\newcommand{\resFNOSeedMax}{0.67\%}
\newcommand{\resFNOMax}{1.4\%}
\newcommand{\resFNOOrig}{0.45\%}

\providecommand{\resSupRelErr}{1.44}
\providecommand{\resSupFinalLoss}{2.8\times10^{-10}}
\providecommand{\resSupAliasErr}{0.07}
\providecommand{\resSupHalfMed}{0.33}
\providecommand{\resSupHalfMin}{0.28}
\providecommand{\resSupHalfMax}{0.40}
\providecommand{\resSupHalfSpline}{0.29}
\providecommand{\resSupTenthMed}{8.2\times10^{-3}}
\providecommand{\resSupTenthSpline}{5.2\times10^{-4}}
\providecommand{\resPIRelErr}{3.7\times10^{-4}}
\providecommand{\resPIInitData}{0.48}
\providecommand{\resPIInitRes}{18.06}
\providecommand{\resPIGradData}{0.55}
\providecommand{\resPIGradRes}{0.21}
\providecommand{\resPIWeightOneMed}{6.3\times10^{-4}}
\providecommand{\resPIWeightTwentyMed}{1.6\times10^{-3}}
\providecommand{\resPIWeightHundredMed}{6.0\times10^{-3}}
\providecommand{\resFFRelErr}{4.7\times10^{-3}}
\providecommand{\resFFRelErrNoFF}{1.02}
\providecommand{\resFFScaleTwoMed}{0.33}
\providecommand{\resFFScaleTenMed}{4.8\times10^{-3}}
\providecommand{\resFwdRelErr}{1.2\%}

\providecommand{\resFwdSeedMin}{1.0\%}
\providecommand{\resFwdSeedMax}{2.5\%}
\providecommand{\resFwdBoundary}{3.3\times10^{-2}}
\providecommand{\resFFScaleFiveMed}{8.2\times10^{-3}}
\providecommand{\resFFScaleTwentyMed}{2.3\times10^{-3}}
\providecommand{\resFFScaleFiftyMed}{1.7\times10^{-2}}
\providecommand{\resFFScaleHundredMed}{0.30}
\providecommand{\resFFRelErrWide}{0.11}
\providecommand{\resFFParamsWide}{12{,}673}
\providecommand{\resFFOmegaInit}{15.4}
\providecommand{\resFFOmegaFinal}{15.2}
\providecommand{\resInvKInit}{1.25}
\providecommand{\resInvK}{0.989}
\providecommand{\resInvRelErr}{8.2\times10^{-4}}
\providecommand{\resInvKSoftMin}{0.85}
\providecommand{\resInvKSoftMax}{0.96}
\providecommand{\resInvKCoarse}{0.990}
\providecommand{\resInvKDiag}{-0.71}
\providecommand{\resInvKNoiseFineMin}{0.86}
\providecommand{\resInvKNoiseFineMax}{1.45}
\providecommand{\resInvKNoiseCoarseMin}{0.79}
\providecommand{\resInvKNoiseCoarseMax}{1.61}
\providecommand{\resDONMean}{2.2\%}
\providecommand{\resDONSeedMin}{2.1\%}
\providecommand{\resDONSeedMax}{2.8\%}
\providecommand{\resDONMax}{4.6\%}
\providecommand{\resDONOrig}{2.2\%}
\providecommand{\resDONXThree}{16\%}
\providecommand{\resDONLsq}{5.8\times10^{-7}}
\providecommand{\resDONCubic}{382\%}
\providecommand{\resDONCubicLsq}{77\%}
\providecommand{\resDONTime}{1.4}
\providecommand{\resDONTrainTime}{171}
\providecommand{\resDONStepMs}{8.5}
\providecommand{\resPIDONSplineErr}{0.082\%}
\providecommand{\resPIDONMean}{3.1\%}
\providecommand{\resPIDONSeedMin}{2.9\%}
\providecommand{\resPIDONSeedMax}{3.1\%}
\providecommand{\resPIDONMax}{7.3\%}
\providecommand{\resPIDONOrig}{2.0\%}
\providecommand{\resPIDONXThree}{20\%}
\providecommand{\resPIDONCubic}{463\%}
\providecommand{\resPIDONStepMs}{14.8}
\providecommand{\resPIDONCubicRefined}{14\%}
\providecommand{\resPIDONFamilyRefined}{106\%}
\providecommand{\resPIDONRefineTime}{3}
\providecommand{\resFNOXThree}{4.1\%}
\providecommand{\resFNOCubic}{37\%}
\providecommand{\resFNOParams}{2{,}368{,}001}
\providecommand{\resFNOResSixteenMean}{46\%}
\providecommand{\resFNOResSixteenMax}{58\%}
\providecommand{\resFNOResThirtyTwoMean}{0.60\%}
\providecommand{\resFNOResThirtyTwoMax}{1.4\%}
\providecommand{\resFNOResSixtyFourMean}{4.6\%}
\providecommand{\resFNOResSixtyFourMax}{9.3\%}
\providecommand{\resFNOResHundredOneMean}{5.7\%}
\providecommand{\resFNOResHundredOneMax}{12\%}
\providecommand{\resFNOResHundredTwentyEightMean}{6.5\%}
\providecommand{\resFNOResHundredTwentyEightMax}{13\%}
\providecommand{\resFNOMean}{0.60\%}
\providecommand{\resFNOSeedMin}{0.57\%}
\providecommand{\resFNOSeedMax}{0.67\%}
\providecommand{\resFNOMax}{1.4\%}
\providecommand{\resFNOOrig}{0.45\%}
\providecommand{\resPIDONRefineSteps}{1{,}000}
\usepackage{booktabs}
\usepackage{tabularx}
\usepackage{array}
\usepackage{enumitem}
\usepackage{graphicx}
\usepackage{tikz}
\usetikzlibrary{arrows.meta}
\usepackage{adjustbox}
\usepackage[colorlinks=true,linkcolor=blue!50!black,citecolor=blue!50!black,urlcolor=blue!50!black,hypertexnames=false]{hyperref}
\usepackage{authblk}
\usepackage{orcidlink}

\newcommand{\Lop}{\mathcal{L}}
\newcommand{\G}{\mathcal{G}}
\newcommand{\J}{\mathcal{J}}
\newcommand{\R}{\mathbb{R}}
\newcommand{\ut}{\tilde{u}}
\newcolumntype{Y}{>{\raggedright\arraybackslash}X}

\newcommand{\pbmlrepo}{https://github.com/romulomontalvao/pbml}

\newcommand{\handsonfigure}[3]{%
  \begin{figure}[htbp]
    \centering
    \IfFileExists{figures/hands_on/#1.pdf}{%
      \includegraphics{figures/hands_on/#1.pdf}}{%
      \fbox{\parbox{0.9\linewidth}{\centering Figure \texttt{#1} not found.}}}
    \caption{#2}
    \label{#3}
  \end{figure}}

\newcommand{\deckfigure}[2]{%
  \IfFileExists{#1}{%
    \begin{figure}[htbp]
      \centering
      \adjustbox{max width=\linewidth, max height=0.45\textheight}{%
        \sffamily\fontsize{10}{12}\selectfont\input{#1}}
      \caption{#2}
    \end{figure}%
  }{}%
}

\theoremstyle{definition}
\newtheorem{definition}{Definition}[section]
\theoremstyle{plain}
\newtheorem{theorem}{Theorem}[section]
\theoremstyle{remark}

\newenvironment{checkquestion}[1]{%
  \par\medskip\noindent\textbf{Check Question #1.}\ \itshape}{\par\medskip}
\newenvironment{answer}{%
  \par\noindent\textbf{Answer.}\ }{\par\medskip}

\title{Physics-Based Machine Learning: Lecture Notes\\[0.4em]
\large Weighted Residual Methods, PINNs and Neural Operators}
\author{R\^omulo M. Silva\,\orcidlink{0000-0003-1755-2605}\thanks{Current
  address: Computational Fluid \& Structural Mechanics (CFSM) Group,
  Department of Mechanical and Manufacturing Engineering, University of
  Calgary, Calgary, Alberta, Canada.}\hspace{0.3em}}
\author{Alvaro L. G. A. Coutinho\,\orcidlink{0000-0002-4764-1142}}
\affil{COPPE -- Federal University of Rio de Janeiro -- UFRJ, Rio de Janeiro, Brazil}
\affil{\href{mailto:romulo.silva@coc.ufrj.br}{\texttt{romulo.silva@coc.ufrj.br}},
  \href{mailto:alvaro@nacad.ufrj.br}{\texttt{alvaro@nacad.ufrj.br}}}

\date{}

\begin{document}
\maketitle

\begin{abstract}
\noindent
These notes accompany a graduate engineering course on physics-based machine
learning. They develop physics-informed neural networks (PINNs) and neural
operators from a single classical idea, the method of weighted residuals.
Starting from a model boundary value problem, the notes present the subregion,
collocation, Galerkin and least-squares methods as different choices of test
space, and compare the linear systems they produce, the regularity they demand
and the norms in which they are optimal. Replacing the fixed basis with a
neural network makes the approximation nonlinear in its parameters, so the
linear solve gives way to optimization. A PINN then appears as discrete least
squares with a neural trial space, and several of its known difficulties,
among them the sensitivity to loss weights and the gap between a small
residual and a small error, are traced to properties of the classical
least-squares method. The final part moves from learning one solution to
learning the solution operator, covering DeepONet, the Fourier neural operator
and physics-informed neural operators, and relates each to a classical basis
expansion. A worked example, check questions with answers, and a list of
open-source codes and benchmark datasets complete the text.
\end{abstract}

\tableofcontents
\bigskip

\section{Introduction}

Physics-based machine learning combines two sources of knowledge about a
system: its governing equations and observed or simulated data. For engineers,
its appeal lies in tasks where classical solvers are expensive or awkward.
Inverse problems identify unknown coefficients from sparse measurements.
Many-query tasks, such as design optimization, uncertainty quantification and
real-time control, need the same equations solved for thousands of inputs.
High-dimensional and geometrically complex problems strain mesh-based methods.
For a single forward solve of a well-understood problem in two or three
dimensions, a tuned finite element or finite volume code remains faster and
more accurate, and the notes say so where it matters.

\paragraph{One idea throughout.}
The notes argue that the main methods of the field extend numerical analysis
rather than break with it. Every method in the text makes the residual of a
differential equation small in some sense. Moving from one method to the next
changes one ingredient at a time: the trial space, the way the residual is
made small, or what is learned (Table~\ref{tab:roadmap}).

\begin{table}[htbp]
\centering
\small
\begin{tabularx}{\linewidth}{@{}>{\raggedright\arraybackslash}p{2.6cm}YYYl@{}}
\toprule
\textbf{Method} & \textbf{What is learned} & \textbf{Trial space} &
  \textbf{How the residual is made small} & \textbf{Sections}\\
\midrule
Classical weighted residuals & Coefficients of one solution &
  Fixed basis, linear in its coefficients &
  Orthogonal to a test space, or minimized in $L^2$, by one linear solve & 2--3\\
PINN & Parameters of one solution &
  Neural network, nonlinear in its parameters &
  Squared residuals summed over sampled points, by optimization & 4--5\\
Neural operator & The map from inputs to solutions &
  Network acting on input functions &
  Indirectly, through solver-generated training pairs & 6.1--6.6\\
Physics-informed neural operator & The map from inputs to solutions &
  Network acting on input functions &
  Training pairs plus a residual term & 6.7\\
\bottomrule
\end{tabularx}
\caption{The thread running through the notes.}
\label{tab:roadmap}
\end{table}

Keeping this thread in view pays off in both directions. Classical results
explain behaviour that otherwise looks like folklore: least-squares theory
helps explain why PINNs are sensitive to their boundary weights, and comparing
DeepONet with a basis expansion shows why it struggles with moving fronts.
Conversely, the neural methods show which classical assumptions, a fixed basis
and a linear map from data to coefficients, are worth relaxing.

\paragraph{Origin of the notes.}
The notes grew out of material we prepared for university courses and short
courses. Since 2021 it has been taught every year in the graduate course
Physics-Based Machine Learning (CPC~815) at COPPE, Federal University of Rio de
Janeiro, which these notes now accompany. Parts of it were first presented
outside the university as the tutorial ``A Short Introduction to
Physics-Informed Neural Networks'' at the Latin American High Performance
Computing Conference (CARLA 2022, Porto Alegre), given with Ant\^onio Tadeu
A.~Gomes (LNCC), and as the six-hour short course ``A Brief Introduction to
Physics-Informed Neural Networks'' at MeComPE 2024 (Computational Mechanics in
Petroleum and Energy, Recife), hosted by LITPEG at the Federal University of
Pernambuco (UFPE) and organized by ABMEC. The material was also taught in a
short course at Petrobras.

\paragraph{Background assumed.}
Readers should know finite differences or finite elements at an introductory
level, the basics of linear algebra and partial differential equations, and
how a neural network is trained by gradient descent and backpropagation.
Section~2.3 introduces the few function spaces needed, $L^2$, $H^1$, $H^1_0$
and $H^2$, with physical motivation rather than proofs.

\paragraph{Notation.}
$\Omega$ is the domain and $\partial\Omega$ its boundary; $\Lop$ is the
differential operator, $f$ the forcing and $g$ the boundary data. The exact
solution is $u$, a classical approximation is $\ut$, and a network
approximation is $u_\theta$, with parameters $\theta$. $R$ denotes the
residual, $\J$ a loss function, and $\G$ the solution operator, with $\G_\theta$
its neural approximation.

\paragraph{Organization.}
\begin{enumerate}[leftmargin=*]
  \item Section~2 states the model problem, defines the residual and
    introduces the weighted residual statement \eqref{eq:wr}.
  \item Section~3 derives the subregion, collocation, Galerkin and
    least-squares methods, compares them on a worked example, and ranks their
    regularity requirements.
  \item Section~4 replaces the fixed basis with a neural network and discusses
    universal approximation and the regularity of networks.
  \item Section~5 builds the PINN loss, interprets it as discrete least
    squares, describes training, data assimilation and inverse problems, and
    lists the main failure modes and the known variants of the loss and ansatz.
  \item Section~6 moves to operator learning: DeepONet, the Fourier neural
    operator and physics-informed neural operators.
  \item Section~7 works through the methods in nine notebooks, from a JAX
    primer to the three operator networks, with code available in the course
    repository.
\end{enumerate}

\paragraph{Using the notes with the slides.}
The slides are in the \texttt{slides} folder of the course
repository,\ \url{\pbmlrepo}. The notes follow the deck in order, one section later: Section~$n$ of the
notes covers Section~$n-1$ of the slides, and equation numbers shift the same
way, so (3.11) here is (2.11) on the slides. Equations
\eqref{eq:A-ls}--\eqref{eq:dls} are additions with no counterpart on the
slides. Each section ends with the check question from the slides and its
answer. A list of open-source implementations and benchmark datasets, and the
references, close the notes.

\section{The Model Problem and the Residual Idea}

Every method in these notes answers one question: how do we make the residual
of an approximate solution small, and in what sense? The methods differ only in
the answer.

\subsection{The boundary value problem}

Let $\Omega \subset \R^n$ be an open, bounded domain with boundary
$\partial\Omega$. We seek $u : \bar{\Omega} \to \R$ such that
\begin{align}
  \Lop[u] &= f \quad \text{in } \Omega, \tag{2.1}\label{eq:pde}\\
  u &= g \quad \text{on } \partial\Omega. \tag{2.2}\label{eq:bc}
\end{align}
Here $\Lop$ is a differential operator, $f$ is a known forcing and $g$ is the
boundary data. The running example is the Poisson equation,
$\Lop = -\nabla^2$, which models steady heat conduction, electrostatics, and
single-phase Darcy pressure.

Sections~2 and~3 assume $\Lop$ is linear. That assumption is what turns each
classical method into a linear system. It is dropped in Section~5, where
nothing in the PINN construction requires it.

\subsection{The residual}

We rarely find $u$ exactly, so we build an approximation $\ut \approx u$ and
measure how badly it fails the equation:
\begin{equation}
  R(x;\ut) = \Lop[\ut](x) - f(x), \qquad x \in \Omega. \tag{2.3}\label{eq:residual}
\end{equation}
If $\ut$ satisfies the boundary condition \eqref{eq:bc}, then $R \equiv 0$ in
$\Omega$ if and only if $\ut$ is the exact solution, provided the problem is
well posed so that its solution is unique. The residual is computable
without knowing $u$. This is its practical value: it is an error indicator we
can evaluate.

The residual is not the error. For linear $\Lop$ the error $e = \ut - u$
satisfies $\Lop[e] = R$, so the two are linked through the operator. A small
residual implies a small error only when the problem is stable, meaning $\Lop$
has a bounded inverse in the norms being used. Keep this in mind in Section~5:
a PINN that reaches a small loss has a small residual at the sampled points,
which is a weaker statement than a small error.

A finite-dimensional $\ut$ cannot make $R$ vanish at every point. The weighted
residual idea is to ask for less: make $R$ vanish on average, against a chosen
family of weights.

\subsection{Function spaces}

The choice of space fixes which integrals exist, which derivatives are
meaningful, and how boundary conditions are imposed. Three spaces cover
everything that follows.

\begin{definition}[$L^2(\Omega)$]
The space of square-integrable functions,
\[
  L^2(\Omega) = \Bigl\{ v : \Omega \to \R \;\Big|\; \int_\Omega \abs{v(x)}^2 \dd{x} < \infty \Bigr\},
  \qquad
  \langle u, v \rangle_{L^2} = \int_\Omega u(x)\,v(x) \dd{x} .
\]
\end{definition}

\begin{definition}[The Sobolev space $H^1(\Omega)$]
\[
  H^1(\Omega) = \bigl\{ v \in L^2(\Omega) \;\big|\; \nabla v \in L^2(\Omega) \bigr\},
\]
where the gradient is taken in the weak sense. The weak derivative agrees with
the classical one where the latter exists, and remains defined across kinks. A
piecewise-linear hat function is in $H^1$ although it is not differentiable at
its nodes.
\end{definition}

\begin{definition}[The space $H^1_0(\Omega)$]
\[
  H^1_0(\Omega) = \bigl\{ v \in H^1(\Omega) \;\big|\; v|_{\partial\Omega} = 0 \bigr\}.
\]
The homogeneous Dirichlet condition is built into the space. Strictly, the
boundary value is taken in the sense of traces, because an $L^2$ function has
no pointwise values on a set of measure zero.
\end{definition}

\paragraph{Why $H^1$ and not $C^1$?}
Consider heat conduction through two bonded materials with different
conductivities. The flux is continuous across the interface, so the temperature
gradient jumps and the temperature has a kink. The physical solution is not in
$C^1$. It is in $H^1$, because its energy is finite:
\[
  \int_\Omega \abs{\nabla v}^2 \dd{x} < \infty .
\]
$L^2$ alone is too large, since its members need not have derivatives at all.
$C^1$ is too small, since it excludes solutions that occur in practice. $H^1$
is the natural energy space for second-order elliptic problems.

On a bounded domain with a reasonable boundary, the spaces nest as
\[
  C^2(\bar{\Omega}) \subset C^1(\bar{\Omega}) \subset H^1(\Omega) \subset L^2(\Omega),
\]
where the bar denotes smoothness up to the boundary.

\begin{definition}[The Sobolev space $H^2(\Omega)$]
Least squares (Section~3.5) needs one more space,
\[
  H^2(\Omega) = \bigl\{ v \in H^1(\Omega) \;\big|\; \text{all second weak
  derivatives of } v \text{ are in } L^2(\Omega) \bigr\},
\]
which sits between the classical and the energy spaces:
$C^2(\bar{\Omega}) \subset H^2(\Omega) \subset H^1(\Omega)$.
\end{definition}

\deckfigure{fig_function_spaces.tex}{Nesting of the function spaces used in these notes.}

\subsection{Trial space, test space, and the weighted residual statement}

Two spaces define a method~\cite{zienkiewicz1983,finlayson1972}. The
\textbf{trial space} $V$ is where we look for
$\ut$. The \textbf{test space} $W$ holds the weight functions $w$. The general
statement is
\begin{equation}
  \text{Find } \ut \in V \text{ such that }
  \int_\Omega w(x)\,R(x;\ut) \dd{x} = 0 \quad \forall\, w \in W. \tag{2.4}\label{eq:wr}
\end{equation}
Read \eqref{eq:wr} as an orthogonality condition: the residual must be
orthogonal, in $L^2$, to every test function. If $W$ were all of $L^2$, the only
residual orthogonal to everything would be zero and we would recover the exact
problem. With a finite-dimensional $W$ we obtain a finite number of equations,
one per test function.

The choice of $W$ names the method (Table~\ref{tab:w}). The deck lists the
first three. Least squares, the fourth, is the one PINNs inherit, and
Section~3.5 develops it.

\begin{table}[htbp]
\centering
\begin{tabularx}{\linewidth}{@{}lYY@{}}
\toprule
\textbf{Test functions} & \textbf{Method} & \textbf{What is enforced}\\
\midrule
Indicators $\mathbf{1}_{\Omega_k}$ of subdomains & Subregion & Zero mean residual on each subdomain\\
Dirac deltas $\delta(x - x_i)$ & Collocation & Zero residual at each point $x_i$\\
The trial basis itself, $W = V$ & Galerkin & Residual orthogonal to the trial space\\
The operator applied to the basis, $w_i = \Lop[\phi_i]$ & Least squares & $L^2$ norm of the residual minimized\\
\bottomrule
\end{tabularx}
\caption{The choice of test space distinguishes the classical methods.}
\label{tab:w}
\end{table}

\begin{checkquestion}{1}
If $w(x) = \delta(x - x_i)$, what does \eqref{eq:wr} reduce to, and what does
it enforce geometrically?
\end{checkquestion}
\begin{answer}
By the sifting property of the Dirac delta,
\[
  \int_\Omega \delta(x - x_i)\,R(x;\ut) \dd{x} = R(x_i;\ut) = 0 .
\]
The residual is pinned to zero at each collocation point and left free in
between. Nothing in the statement controls how large $R$ becomes between
points, which is why point placement matters in collocation methods.
\end{answer}

\section{Classical Weighted Residual Methods}

With a linear operator and a fixed basis, every weighted residual method
reduces to a linear system $\mathbf{A}\mathbf{c} = \mathbf{b}$. The methods
differ in how each row of $\mathbf{A}$ is built and in how smooth the basis
must be. Zienkiewicz and Morgan~\cite{zienkiewicz1983} develop all of them, and
the finite element method, from this single viewpoint.

\subsection{Approximation setup}

We approximate $u$ by a finite combination of prescribed basis functions
$\{\phi_j\}_{j=1}^N \subset V$, each satisfying the boundary conditions:
\begin{equation}
  \ut(x) = \sum_{j=1}^{N} c_j\,\phi_j(x). \tag{3.1}\label{eq:ansatz}
\end{equation}
The coefficients $c_j \in \R$ are the only unknowns. Substituting into
\eqref{eq:residual} and using linearity of $\Lop$ gives
\begin{equation}
  R(x;\ut) = \sum_{j=1}^{N} c_j\,\Lop[\phi_j](x) - f(x). \tag{3.2}\label{eq:res-lin}
\end{equation}
The residual is affine in $\mathbf{c}$. Any $N$ linear conditions on $R$
therefore give $N$ linear equations in $N$ unknowns. This structure disappears
in Section~4, when the approximation becomes nonlinear in its parameters.

\subsection{The subregion (subdomain) method}\label{sec:subdomain}

Partition $\Omega$ into $N$ non-overlapping subdomains
$\Omega_1, \ldots, \Omega_N$ and take the indicator function of each as a test
function, $w_k = \mathbf{1}_{\Omega_k}$. Condition \eqref{eq:wr} becomes
\begin{equation}
  \int_{\Omega_k} R(x;\ut) \dd{x} = 0, \qquad k = 1,\ldots,N. \tag{3.3}\label{eq:subregion}
\end{equation}
Substituting \eqref{eq:res-lin} gives
\begin{equation}
  \sum_{j=1}^N c_j \int_{\Omega_k} \Lop[\phi_j](x) \dd{x} = \int_{\Omega_k} f(x) \dd{x},
  \qquad k = 1, \ldots, N, \tag{3.4}
\end{equation}
which is the system $\mathbf{A}\mathbf{c} = \mathbf{b}$ with
\begin{equation}
  A_{kj} = \int_{\Omega_k} \Lop[\phi_j](x) \dd{x}, \qquad
  b_k = \int_{\Omega_k} f(x) \dd{x}. \tag{3.5}\label{eq:A-sub}
\end{equation}
The mean residual over each subdomain is zero, though $R$ may be nonzero
locally. Readers who know the finite volume method will recognize it here. For
a divergence-form operator, the divergence theorem turns each subdomain
integral into a flux balance over the subdomain boundary, which is local
conservation.

\subsection{The collocation method}

Choose $N$ distinct points $x_1, \ldots, x_N \in \Omega$ and take Dirac deltas
centred on them as test functions, $w_k(x) = \delta(x - x_k)$. By the sifting
property, \eqref{eq:wr} becomes
\begin{equation}
  R(x_k;\ut) = 0, \qquad k = 1,\ldots,N, \tag{3.6}\label{eq:colloc}
\end{equation}
that is,
\begin{equation}
  \sum_{j=1}^N c_j\,\Lop[\phi_j](x_k) = f(x_k), \qquad k = 1,\ldots,N, \tag{3.7}
\end{equation}
and the system has
\begin{equation}
  A_{kj} = \Lop[\phi_j](x_k), \qquad b_k = f(x_k). \tag{3.8}\label{eq:A-col}
\end{equation}
No integrals are needed, which makes collocation the cheapest method to
assemble. The price is regularity. $\Lop[\ut]$ must exist pointwise, so for
$\Lop = -\nabla^2$ the basis must be twice continuously differentiable.
Piecewise-linear finite elements are excluded. Global polynomials, splines of
sufficient degree, and radial basis functions qualify.

\subsection{The Galerkin method}\label{sec:galerkin}

Galerkin takes the test space equal to the trial space, $w = \phi_i$ for
$i = 1,\ldots,N$:
\begin{equation}
  \int_\Omega \phi_i(x)\,R(x;\ut) \dd{x} = 0, \qquad i = 1,\ldots,N. \tag{3.9}\label{eq:galerkin}
\end{equation}
Substituting \eqref{eq:res-lin},
\begin{equation}
  \sum_{j=1}^N c_j \int_\Omega \phi_i\,\Lop[\phi_j] \dd{x} = \int_\Omega \phi_i\,f \dd{x}, \tag{3.10}
\end{equation}
so that
\begin{equation}
  A_{ij} = \int_\Omega \phi_i\,\Lop[\phi_j] \dd{x}, \qquad
  b_i = \int_\Omega \phi_i\,f \dd{x}. \tag{3.11}\label{eq:A-gal}
\end{equation}
Geometrically, the residual is orthogonal to the whole trial space. Its $L^2$
projection onto $V^h$ is zero.

\deckfigure{fig_wr_methods.tex}{The three classical weighted residual methods compared.}

\paragraph{The weak form.}
As written, \eqref{eq:A-gal} still needs $\Lop[\phi_j]$ to be integrable, which
rules out hat functions. For $\Lop = -\nabla^2$, Green's identity moves one
derivative from the trial function onto the test function:
\[
  -\int_\Omega \phi_i\,\nabla^2\ut \dd{x}
  = \int_\Omega \nabla\phi_i\cdot\nabla\ut \dd{x}
  - \int_{\partial\Omega} \phi_i\,\pdv{\ut}{n}\dd{s} .
\]
With homogeneous Dirichlet data ($g = 0$) and $\phi_i \in H^1_0(\Omega)$, the
boundary integral vanishes and we obtain
\begin{equation}
  \int_\Omega \nabla\phi_i\cdot\nabla\ut \dd{x} = \int_\Omega \phi_i\,f \dd{x}. \tag{3.12}\label{eq:weak}
\end{equation}
Only first derivatives appear, so $\ut$ need only lie in $H^1_0(\Omega)$.
Integration by parts shares the derivatives evenly between trial and test
functions. This is why piecewise-linear elements can solve a second-order
equation, and why the Galerkin weak form is the foundation of the finite
element method~\cite{hughes1987}.

For a symmetric, coercive problem such as Poisson, the matrix
$A_{ij} = \int_\Omega \nabla\phi_i\cdot\nabla\phi_j \dd{x}$ is symmetric positive
definite. In that case the Galerkin solution is the best approximation to $u$
from $V^h = \operatorname{span}\{\phi_1,\ldots,\phi_N\}$, measured in the
energy norm. This follows from Galerkin orthogonality; C\'ea's lemma gives the
corresponding quasi-optimality bound when the problem is not symmetric.

\subsection{The least-squares method}

Least squares minimizes the residual instead of making it orthogonal to a test
space, and it is the classical method that PINNs inherit. Section~5 shows that
the PINN loss is its discrete, nonlinear version.

\paragraph{The principle.}
Minimize the squared $L^2$ norm of the residual over the coefficients:
\[
  \min_{\mathbf{c}} \int_\Omega R(x;\ut)^2 \dd{x} .
\]
Setting the derivative with respect to each $c_i$ to zero gives
\[
  \int_\Omega \pdv{R}{c_i}\,R \dd{x}
  = \int_\Omega \Lop[\phi_i]\,R \dd{x} = 0, \qquad i = 1,\ldots,N .
\]
This is \eqref{eq:wr} with test functions
$w_i = \partial R/\partial c_i = \Lop[\phi_i]$. Least squares is therefore a
weighted residual method whose weights are the basis functions after the
operator has acted on them~\cite{finlayson1972}. It coincides with Galerkin
only when the functions $\Lop[\phi_i]$ span the same space as the $\phi_i$,
which is not the general case.

\paragraph{The linear system.}
Substituting \eqref{eq:res-lin} gives $\mathbf{A}\mathbf{c} = \mathbf{b}$ with
\begin{equation}
  A_{ij} = \int_\Omega \Lop[\phi_i]\,\Lop[\phi_j] \dd{x}, \qquad
  b_i = \int_\Omega \Lop[\phi_i]\,f \dd{x}. \tag{3.13}\label{eq:A-ls}
\end{equation}
$\mathbf{A}$ is the Gram matrix of the functions $\Lop[\phi_j]$. It is
symmetric and positive semidefinite for every linear $\Lop$, and positive
definite when the $\Lop[\phi_j]$ are linearly independent. Galerkin's matrix
\eqref{eq:A-gal} is symmetric only when $\Lop$ is self-adjoint. This is the
main attraction of least squares: convection-dominated and other
non-self-adjoint problems still yield a symmetric positive definite system,
which conjugate gradients can solve.

The method has two costs.
\begin{itemize}[leftmargin=*]
  \item \textbf{Conditioning.} The Gram matrix of the $\Lop[\phi_j]$ in effect
    squares the operator. For a second-order problem discretized with mesh
    size $h$, its condition number grows like $h^{-4}$, against $h^{-2}$ for
    Galerkin.
  \item \textbf{Regularity.} $\Lop[\ut]$ must be square-integrable. For the
    Poisson problem this means $\ut \in H^2(\Omega)$, so finite element basis
    functions must be $C^1$ across element boundaries, which is awkward to
    build in two and three dimensions. Integration by parts cannot lower the
    requirement, because $\Lop[\ut]$ appears squared. The standard remedy
    rewrites the equation as a first-order system,
    $\boldsymbol{\sigma} + \nabla u = 0$ and $\nabla\cdot\boldsymbol{\sigma} = f$,
    and applies least squares to that system. Only first derivatives then
    appear, and ordinary $C^0$ elements suffice. This is first-order system
    least squares~\cite{cai1994,bochev2009}.
\end{itemize}

\paragraph{What least squares minimizes.}
When the basis satisfies the boundary conditions, the residual is
$R = \Lop[e]$, where $e = \ut - u$ is the error. Least squares therefore picks
the member of $V^h$ with the smallest $\norm{\Lop[e]}_{L^2(\Omega)}$. Like
Galerkin, it is a best approximation, but in a different norm. For the Poisson
problem with homogeneous Dirichlet data on a convex or smooth domain,
$\norm{\nabla^2 v}_{L^2(\Omega)}$ is equivalent to the $H^2$ norm of $v$, a
consequence of elliptic regularity. Galerkin minimizes the error in the energy
norm, built from first derivatives; least squares minimizes it in a norm built
from second derivatives. Section~3.6 shows what that difference means in
practice.

\paragraph{Boundary conditions.}
If the basis does not satisfy $u = g$, least squares adds a boundary term to
the functional:
\begin{equation}
  \min_{\mathbf{c}}\; \int_\Omega R^2 \dd{x}
  + \lambda \int_{\partial\Omega} (\ut - g)^2\dd{s}. \tag{3.14}\label{eq:ls-bc}
\end{equation}
The weight $\lambda$ has consequences. For a second-order problem, the boundary
norm that matches $\norm{\Lop[e]}$ in strength is the fractional Sobolev norm of
$H^{3/2}(\partial\Omega)$, not the $L^2$ norm used in \eqref{eq:ls-bc}. With an
$L^2$ boundary term the functional is no longer equivalent to an error norm,
and the computed solution depends on $\lambda$. Least-squares finite element
practice compensates with weighted or mesh-dependent boundary
terms~\cite{bochev2009}. This is the classical origin of the $\lambda_b$
problem of Section~5.

\paragraph{Discrete least squares.}
Replace the integrals with sums over $M > N$ points $x_1, \ldots, x_M$:
\begin{equation}
  \min_{\mathbf{c}}\; \sum_{k=1}^{M} R(x_k;\ut)^2
  = \min_{\mathbf{c}}\; \norm{\mathbf{A}\mathbf{c} - \mathbf{b}}_2^2, \qquad
  A_{kj} = \Lop[\phi_j](x_k), \quad b_k = f(x_k). \tag{3.15}\label{eq:dls}
\end{equation}
Here $\mathbf{A}$ is the collocation matrix \eqref{eq:A-col}, now rectangular
with $M$ rows: this is overdetermined collocation. With $M = N$ and
$\mathbf{A}$ nonsingular it reduces to collocation, and as $M$ grows with
well-spread points it approaches the continuous method \eqref{eq:A-ls}. The
normal equations $\mathbf{A}^{\mathsf{T}}\mathbf{A}\mathbf{c} =
\mathbf{A}^{\mathsf{T}}\mathbf{b}$ square the condition number, so in practice
\eqref{eq:dls} is solved with a QR factorization or another orthogonal
least-squares solver. Collocation samples the residual; discrete least squares
samples it and then averages its square. Section~4.2 replaces the fixed basis
with random neural features, and Section~5 makes the basis trainable.
Equation~\eqref{eq:dls} is the template for both.

\subsection{Worked example: one unknown, four methods}

A one-term approximation of a 1D Poisson problem shows that the four methods
give different answers from the same trial space. Take
\[
  -u'' = \pi^2 \sin(\pi x) \ \text{ on } (0,1), \qquad u(0) = u(1) = 0,
\]
with exact solution $u(x) = \sin(\pi x)$, so $u(1/2) = 1$. Use the single basis
function $\phi(x) = x(1-x)$, which satisfies both boundary conditions. Then
$\ut = c\,x(1-x)$, $\Lop[\phi] = 2$, and
\[
  R(x;c) = 2c - \pi^2 \sin(\pi x).
\]
Each method gives one equation for $c$:
\begin{itemize}[leftmargin=*]
  \item \textbf{Subregion}, with one subdomain equal to $(0,1)$:
    $\int_0^1 R \dd{x} = 2c - 2\pi = 0$, so $c = \pi$.
  \item \textbf{Collocation} at $x = 1/2$: $R(1/2) = 2c - \pi^2 = 0$, so
    $c = \pi^2/2$.
  \item \textbf{Galerkin}: using $\int_0^1 x(1-x)\sin(\pi x) \dd{x} = 4/\pi^3$,
    we get $\int_0^1 x(1-x)\,R \dd{x} = c/3 - 4/\pi = 0$, so $c = 12/\pi$.
  \item \textbf{Least squares}: the weight is $\partial R/\partial c = 2$, a
    constant, so the equation is the subregion one and $c = \pi$.
\end{itemize}

\begin{table}[htbp]
\centering
\begin{tabular}{@{}llcc@{}}
\toprule
\textbf{Method} & $c$ & $\ut(1/2)$ & \textbf{Error at $x = 1/2$}\\
\midrule
Galerkin      & $12/\pi \approx 3.820$   & 0.955 & $-4.5\%$\\
Subregion     & $\pi \approx 3.142$      & 0.785 & $-21.5\%$\\
Least squares & $\pi \approx 3.142$      & 0.785 & $-21.5\%$\\
Collocation   & $\pi^2/2 \approx 4.935$  & 1.234 & $+23.4\%$\\
\bottomrule
\end{tabular}
\caption{One-term approximations of $-u'' = \pi^2\sin(\pi x)$ with
$\ut = c\,x(1-x)$. The exact value is $u(1/2) = 1$.}
\label{tab:example}
\end{table}

Two lessons carry forward. First, forcing $R = 0$ at a point says little about
$R$ elsewhere: the collocation residual vanishes at the midpoint and equals
$\pi^2$ at both ends.

Second, Galerkin and least squares are each the best one-term approximation,
but in different norms. Galerkin's $c = 12/\pi$ minimizes
$\int_0^1 (\ut' - u')^2 \dd{x}$, the energy norm of the error. Least squares'
$c = \pi$ minimizes $\int_0^1 (\ut'' - u'')^2 \dd{x}$, because here
$R = -(\ut'' - u'')$. Weighting second derivatives buys nothing at the
midpoint, where the least-squares error is almost five times Galerkin's.
Collocation is the best approximation in no norm. A small least-squares
residual is a statement about the error in a strong norm, a point Section~5
returns to.

With more basis functions all four methods converge. The example concerns how
they spend a limited number of degrees of freedom, not which one is correct.

\subsection{Regularity ranking}

The methods order by how much smoothness they demand of $\ut$ for the Poisson
problem (Table~\ref{tab:regularity}).

\begin{table}[htbp]
\centering
\begin{tabularx}{\linewidth}{@{}llY@{}}
\toprule
\textbf{Method} & \textbf{Requirement on $\ut$} & \textbf{Reason}\\
\midrule
Collocation & $C^2(\Omega)$ & $\Lop[\ut]$ is evaluated pointwise\\
Least squares \eqref{eq:A-ls} & $H^2(\Omega)$ & $\Lop[\ut]$ appears squared, so no integration by parts\\
Subregion & $\Lop[\ut]$ integrable on each $\Omega_k$ & Only subdomain integrals appear\\
Galerkin, strong form \eqref{eq:A-gal} & $\phi_i\,\Lop[\ut]$ integrable & Integrated against $\phi_i$\\
Galerkin, weak form \eqref{eq:weak} & $H^1_0(\Omega)$ & One derivative moved to the test function\\
First-order system least squares & $H^1$ for $u$; $\nabla\cdot\boldsymbol{\sigma} \in L^2$ & Only first derivatives appear\\
\bottomrule
\end{tabularx}
\caption{Regularity required of the approximation, strongest first.}
\label{tab:regularity}
\end{table}

Hat functions illustrate the ranking: they are continuous, with a
piecewise-constant first derivative and no classical second derivative. They
are admissible for the weak form and for nothing above it.

\deckfigure{fig_regularity.tex}{Regularity classes of functions.}
\deckfigure{fig_fem_basis.tex}{Regularity of finite element basis functions.}

\begin{checkquestion}{2}
(a) What is the fundamental difference in how the matrix entry is constructed
in \eqref{eq:A-sub}, \eqref{eq:A-col} and \eqref{eq:A-gal}?
(b) Which method requires the highest regularity on $\ut$, and why?
(c) Extension: where does least squares \eqref{eq:A-ls} fit in (a) and (b)?
\end{checkquestion}
\begin{answer}
(a) Subregion integrates $\Lop[\phi_j]$ over a subdomain. Collocation evaluates
$\Lop[\phi_j]$ at a point, with no integration. Galerkin integrates
$\Lop[\phi_j]$ against another basis function over the whole domain. The
progression is from local averages, to point samples, to global projections.

(b) Collocation. Every derivative in $\Lop$ must exist classically at each
collocation point, which for the Laplacian means $C^2$. The Galerkin weak form
needs only $H^1_0$.

(c) Least squares integrates the product of two operator images,
$\Lop[\phi_i]\,\Lop[\phi_j]$, over the whole domain. Of the four methods it is
the only one whose matrix is symmetric for every linear $\Lop$. In regularity
it sits just below collocation: $H^2$ for the Poisson problem, against $C^2$
for collocation and $H^1_0$ for the Galerkin weak form. The first-order system
reformulation brings it down to first derivatives.
\end{answer}

\section{From Classical Bases to Neural Networks}

Replacing the fixed basis with a neural network changes one thing: the
approximation becomes nonlinear in its parameters. The linear solve is lost and
an optimization problem takes its place.

\subsection{The classical approximation revisited}

The expansion \eqref{eq:ansatz} is linear in the coefficients $c_j$, with basis
functions chosen before any computation. Two consequences follow.
\begin{enumerate}[label=(\alph*)]
  \item Any weighted residual condition yields a linear system
    $\mathbf{A}\mathbf{c} = \mathbf{b}$.
  \item Accuracy is bounded by the approximation power of
    $V^h = \operatorname{span}\{\phi_1,\ldots,\phi_N\}$. If $u$ has a boundary
    layer or a front and the basis cannot resolve it, no choice of
    $\mathbf{c}$ helps.
\end{enumerate}
The second point is the limitation. A tensor-product grid with $m$ points per
direction needs $m^n$ unknowns in $n$ dimensions. At $m = 100$ this is $10^6$
unknowns for $n = 3$ and $10^{12}$ for $n = 6$. Parametric studies, uncertainty
quantification, and kinetic or stochastic PDEs reach such dimensions routinely.
This growth is the \textbf{curse of dimensionality}. Complex geometry adds a
second cost, since mesh generation can dominate the engineering effort.

\subsection{The neural network ansatz}

Define the approximation as a network with parameters $\theta \in \R^p$:
\begin{equation}
  u_\theta(x) = \mathcal{N}(x;\theta). \tag{4.1}\label{eq:nn}
\end{equation}
For one hidden layer with $m$ neurons and activation $\sigma$,
\begin{equation}
  u_\theta(x) = \sum_{k=1}^{m} \alpha_k\,
  \sigma\!\Bigl(\sum_{i=1}^{n} w_{ki}\,x_i + b_k\Bigr) + \beta,
  \tag{4.2}\label{eq:shallow}
\end{equation}
with $\theta = \{\alpha_k, w_{ki}, b_k, \beta\}$.

Compare \eqref{eq:shallow} with \eqref{eq:ansatz} term by term. The outer
weights $\alpha_k$ play the role of the coefficients $c_j$. The functions
$\sigma(w_k \cdot x + b_k)$ play the role of the basis functions $\phi_j$. The
difference is that the inner weights $w_k$ and biases $b_k$ are also unknowns,
so the basis moves during training.

This gives a useful intermediate case. Freeze the inner weights at random
values and train only $\alpha$. The model is then linear in its unknowns, and
overdetermined collocation gives exactly the discrete least-squares problem
\eqref{eq:dls}. This is the random-feature or extreme learning machine
approach, which, combined with domain decomposition, is a competitive PDE
solver in its own right~\cite{dong2021}. It makes plain that the adaptivity of the
basis, and not the network as such, is what separates Section~4 from Section~3.

Adaptivity has a cost. $u_\theta$ depends nonlinearly on the inner parameters,
so the residual is nonlinear in $\theta$ even when $\Lop$ is linear. No linear
system exists. We must \textbf{optimize}.

\subsection{The function space of neural networks}

The set of functions a fixed architecture can represent is
\begin{equation}
  \mathcal{F}_\theta = \bigl\{ \mathcal{N}(\cdot\,;\theta) \;\big|\; \theta \in \R^p \bigr\}.
  \tag{4.3}\label{eq:Ftheta}
\end{equation}
This set is not a linear subspace. The sum of two networks of width $m$ is
generally a network of width $2m$, which lies outside the set. Classical tools
that rely on linearity, such as Galerkin orthogonality and C\'ea's lemma, are
therefore unavailable. What we have instead is density.

\begin{theorem}[Universal approximation \cite{cybenko1989,hornik1991}]
\label{thm:uat}
Let $\bar{\Omega} \subset \R^n$ be compact and let $\sigma$ be a continuous
sigmoidal activation. For any $f \in C(\bar{\Omega})$ and any $\varepsilon > 0$
there is a network $u_\theta$ of the form \eqref{eq:shallow} such that
\begin{equation}
  \sup_{x \in \bar{\Omega}} \abs{u_\theta(x) - f(x)} < \varepsilon. \tag{4.4}\label{eq:uat}
\end{equation}
\end{theorem}

The result extends to any continuous activation that is not a
polynomial~\cite{leshno1993}. The theorem is an existence statement, and its
limits matter in practice:
\begin{itemize}[leftmargin=*]
  \item It gives no bound on the width $m$ needed for a given $\varepsilon$.
  \item It does not say how to find $\theta$, or whether gradient descent will
    find it.
  \item It controls $u_\theta$ in the uniform norm only. A PINN needs the
    derivatives of $u_\theta$ to approximate those of $u$. Extensions covering
    derivatives exist for sufficiently smooth activations~\cite{hornik1991},
    but the basic statement does not provide them.
\end{itemize}
In finite element terms, the theorem is the analogue of saying that the union
of all meshes is dense in $H^1$. It is necessary, and it is far from an error
estimate.

\subsection{Regularity of neural networks}

A network with a smooth activation ($\tanh$, sigmoid, softplus, sine) is a
composition of smooth maps, so
\begin{equation}
  u_\theta \in C^\infty(\Omega). \tag{4.5}\label{eq:smooth}
\end{equation}
Recall the ranking of Table~\ref{tab:regularity}. Collocation was the cheapest
method to assemble and the most demanding in regularity. Smooth networks
satisfy that demand at no cost, and \textbf{automatic differentiation} supplies
exact derivatives at any point. No mesh, no element construction, and no
quadrature are needed. This is why neural networks pair naturally with
collocation.

\paragraph{Warning: ReLU.}
A ReLU network is continuous and piecewise linear, so its second derivatives
vanish wherever they exist. The Laplacian of a ReLU network is zero almost
everywhere, and a strong-form residual built on it carries no information.
PINNs therefore use $\tanh$, sine, or other smooth activations. ReLU remains
usable in weak or variational formulations, which need only first derivatives.

Smoothness also has a drawback. A $C^\infty$ ansatz represents kinks, shocks,
and material interfaces poorly. These are the same solutions that motivated
$H^1$ in Section~2.3. Networks tend to smear them, and specialized
architectures or domain decomposition are used when they matter.

\begin{checkquestion}{3}
With the network approximation \eqref{eq:nn} we still write
$R(x;u_\theta) = \Lop[u_\theta](x) - f(x)$.
(a) Can we still write a linear system
$\mathbf{A}\boldsymbol{\theta} = \mathbf{b}$? Why or why not?
(b) If not, what replaces the linear system as the mechanism to find $\theta$?
\end{checkquestion}
\begin{answer}
(a) No. $u_\theta$ is nonlinear in $\theta$, so the residual is a nonlinear
function of $\theta$. The factorization in \eqref{eq:res-lin} relied on $\ut$
being a linear combination of fixed functions. The exception noted in
Section~4.2 confirms the rule: freeze the inner weights and the linear system
returns.

(b) Optimization. Define a scalar loss $\J(\theta)$ that measures the size of
the residual and minimize it with gradient-based methods such as Adam or
L-BFGS, using gradients from automatic differentiation.
\end{answer}

\section{Physics-Informed Neural Networks (PINNs)}

A PINN~\cite{raissi2019} is discrete least squares, equation \eqref{eq:dls},
with a neural network as its trial space. It takes the pointwise residual of Section~3.3, the
least-squares principle of Section~3.5, and the ansatz of Section~4.

\subsection{The core idea}\label{sec:pinn-core}

Represent the solution of \eqref{eq:pde}--\eqref{eq:bc} by a network $u_\theta$
and define two residuals. In the interior,
\begin{equation}
  R(x;\theta) = \Lop[u_\theta](x) - f(x), \qquad x \in \Omega, \tag{5.1}\label{eq:pinn-res}
\end{equation}
and on the boundary,
\begin{equation}
  R_{\partial\Omega}(x;\theta) = u_\theta(x) - g(x), \qquad x \in \partial\Omega. \tag{5.2}\label{eq:pinn-bres}
\end{equation}
The boundary residual is new. In Section~3 the basis functions satisfied the
boundary conditions by construction. A generic network does not, so the
boundary condition becomes one more equation to be satisfied approximately.

Classical collocation used $N$ points for $N$ unknowns and solved $R = 0$
exactly, as in \eqref{eq:colloc}. A PINN does not attempt to solve $R = 0$.
Like discrete least squares, it samples as many points as desired and minimizes
the sum of squared residuals over them.
Hard constraints become soft penalties. From here on, $\Lop$ may be nonlinear.
Nothing below changes.

\subsection{The PINN loss function}\label{sec:pinn-loss}

Sample interior points $\{x_r^{(i)}\}_{i=1}^{N_r} \subset \Omega$ and boundary
points $\{x_b^{(i)}\}_{i=1}^{N_b} \subset \partial\Omega$, and define
\begin{align}
  \J_r(\theta) &= \frac{1}{N_r}\sum_{i=1}^{N_r}
  \abs\Big{\Lop[u_\theta]\bigl(x_r^{(i)}\bigr) - f\bigl(x_r^{(i)}\bigr)}^2,
  \tag{5.3}\label{eq:Jr}\\
  \J_b(\theta) &= \frac{1}{N_b}\sum_{i=1}^{N_b}
  \abs\Big{u_\theta\bigl(x_b^{(i)}\bigr) - g\bigl(x_b^{(i)}\bigr)}^2,
  \tag{5.4}\label{eq:Jb}\\
  \J(\theta) &= \lambda_r\,\J_r(\theta) + \lambda_b\,\J_b(\theta).
  \tag{5.5}\label{eq:J}
\end{align}
The weights $\lambda_r, \lambda_b > 0$ balance PDE fidelity against boundary
fidelity. They are not cosmetic. The two terms have different physical units
and can differ by orders of magnitude, so their ratio largely decides which
constraint the optimizer attends to.

\paragraph{Connection to weighted residuals.}
If the interior points are drawn uniformly from $\Omega$, the sample mean in
\eqref{eq:Jr} is a Monte Carlo estimate of the mean of $R^2$ over the domain:
\[
  \J_r(\theta) \;\approx\; \frac{1}{\abs{\Omega}}\int_\Omega \abs{R(x;\theta)}^2 \dd{x}
  \;=\; \frac{1}{\abs{\Omega}}\,\norm{R}_{L^2(\Omega)}^2 .
\]
The sampling error decays like $N_r^{-1/2}$ regardless of dimension, which is
one reason PINNs remain usable in high dimensions. The estimate holds only for
a fixed $\theta$. Once $\theta$ has been trained on the same points, the
training loss tends to underestimate the true residual norm, and the gap is a
generalization error that must be bounded separately~\cite{mishra2023}.

So $\J_r$ is a discrete $L^2$ norm of the residual, and minimizing it is the
discrete least-squares method \eqref{eq:dls}, with $u_\theta$ in place of the
linear expansion. The stationarity condition makes the
weighted residual structure explicit:
\[
  \pdv{\J_r}{\theta_j}
  = \frac{2}{N_r}\sum_{i=1}^{N_r}
  \pdv{R}{\theta_j}\bigl(x_r^{(i)};\theta\bigr)\,
  R\bigl(x_r^{(i)};\theta\bigr) = 0 .
\]
This is the discrete form of \eqref{eq:wr} with test functions
$w_j = \partial R/\partial\theta_j$. For a linear $\Lop$ these are
$w_j = \Lop[\partial u_\theta/\partial\theta_j]$: the least-squares weights
$\Lop[\phi_j]$ of Section~3.5, with the tangent functions
$\partial u_\theta/\partial\theta_j$ in place of the fixed basis. For a
nonlinear $\Lop$, the operator is replaced by its linearization at $u_\theta$.
PINNs are often described as
``Galerkin-like, implemented via collocation'', or as collocation with Dirac
deltas as test functions. Both descriptions capture part of the picture. The
precise statement is that the residual is sampled by collocation and weighted
by least squares, with test functions that depend on $\theta$ and change during
training.

\subsection{The training problem}

Training solves
\begin{equation}
  \theta^* = \arg\min_{\theta \in \R^p} \J(\theta) \tag{5.6}\label{eq:train}
\end{equation}
by iterations of the form
\begin{equation}
  \theta^{(k+1)} = \theta^{(k)} - \eta\,\nabla_\theta \J\bigl(\theta^{(k)}\bigr),
  \tag{5.7}\label{eq:gd}
\end{equation}
where $\eta > 0$ is the learning rate. The problem is nonconvex, with $p$
typically between $10^3$ and $10^6$ for a PINN; larger operator networks reach
$10^7$. A common recipe runs Adam first, for
robustness, and then L-BFGS, a quasi-Newton method that converges faster near a
minimum.

The gradient of one squared residual is, by the chain rule,
\begin{equation}
  \nabla_\theta \abs\big{R(x_r;\theta)}^2
  = 2\,R(x_r;\theta)\,\nabla_\theta\bigl[\Lop[u_\theta](x_r)\bigr].
  \tag{5.8}\label{eq:chain}
\end{equation}
The last factor is a mixed derivative: spatial derivatives of $u_\theta$ to
form $\Lop$, then parameter derivatives of the result. Automatic
differentiation is used twice, with respect to different variables:
\begin{enumerate}
  \item Forward pass: evaluate $u_\theta(x)$.
  \item Differentiate with respect to $x$ to obtain $\nabla_x u_\theta$,
    $\nabla_x^2 u_\theta$, and so on.
  \item Assemble the residual $R = \Lop[u_\theta] - f$.
  \item Form the loss $\J$.
  \item Differentiate with respect to $\theta$ by backpropagation.
\end{enumerate}
Step~2 dominates the cost. Each additional order of spatial derivative
lengthens the computational graph that step~5 must traverse, and a Laplacian in
$n$ dimensions needs $n$ second derivatives. A PINN epoch is therefore several
times more expensive than a supervised epoch on the same network and points.

\subsection{Incorporating data}

Given $N_d$ measurements $\{(x_d^{(i)}, u_d^{(i)})\}_{i=1}^{N_d}$ of the
solution, add a data misfit:
\begin{align}
  \J_d(\theta) &= \frac{1}{N_d}\sum_{i=1}^{N_d}
  \abs\Big{u_\theta\bigl(x_d^{(i)}\bigr) - u_d^{(i)}}^2,
  \tag{5.9}\label{eq:Jd}\\
  \J(\theta) &= \lambda_r\,\J_r(\theta) + \lambda_b\,\J_b(\theta) + \lambda_d\,\J_d(\theta).
  \tag{5.10}\label{eq:Jfull}
\end{align}
The classical methods of Section~3 use only the PDE. A PINN satisfies the PDE,
the boundary conditions, and the data in one optimization, and treats them
alike.

This makes \textbf{inverse problems} inexpensive to pose. Consider steady
diffusion with an unknown coefficient $k$:
\[
  -\nabla\cdot\bigl(k\,\nabla u\bigr) = f .
\]
Append $k$ to the trainable parameters, or represent $k(x)$ by a second
network, and minimize \eqref{eq:Jfull} unchanged. The code for the inverse
problem differs from the forward one by a line. Whether $k$ is identifiable
from the available data is a separate question that the method does not answer.

\subsection{What can go wrong}\label{sec:pinn-failures}

A small loss does not certify a small error, and several failure modes are well
documented.
\begin{itemize}[leftmargin=*]
  \item \textbf{Nonconvexity.} Gradient descent can stall in poor local minima
    or at saddle points. Results depend on initialization, architecture,
    optimizer, and learning-rate schedule. No convergence guarantee of the
    classical kind exists. The PDE residual itself makes the loss harder to
    optimize: for convection and reaction problems with large coefficients,
    training can fail although the network could represent the
    solution~\cite{krishnapriyan2021}.
  \item \textbf{Loss imbalance.} Gradients of $\J_r$ and $\J_b$ often differ by
    orders of magnitude, so one term dominates the update. Adaptive weighting
    schemes rescale the $\lambda$'s during training~\cite{wang2021}.
  \item \textbf{Spectral bias.} Networks fit low-frequency content first and
    high-frequency content slowly~\cite{rahaman2019}. Multiscale and sharply
    varying solutions are hard. Fourier feature embeddings of the input
    mitigate the problem~\cite{tancik2020}.
  \item \textbf{Residual versus error.} Section~3.5 showed that the
    least-squares functional controls the error in a strong norm, $H^2$ for
    the Poisson problem, and only when the boundary term is measured in a
    matching norm. The PINN loss inherits both facts. Its $L^2$ boundary
    penalty is weaker than the matching norm, so a small loss can coexist with
    a larger error than the interior residual suggests, and the result depends
    on $\lambda_b$. For PDEs that are not stable in the norms used, a small
    residual says even less.
  \item \textbf{Cost.} For a single forward solve in low dimension, a tuned
    classical solver is usually faster and more accurate. PINNs are most
    competitive for inverse problems, sparse-data assimilation, and
    high-dimensional or mesh-hostile settings.
\end{itemize}

One remedy returns to Section~3. Boundary conditions can be imposed exactly by
building them into the ansatz~\cite{lagaris1998}:
\[
  u_\theta(x) = \tilde{g}(x) + d(x)\,\mathcal{N}(x;\theta).
\]
Here $\tilde{g}$ is any smooth extension of the boundary data and $d$ vanishes
on $\partial\Omega$, for instance a distance function. The trial space then
satisfies the boundary conditions by construction, as in classical methods.
$\J_b$ and $\lambda_b$ disappear.

\deckfigure{fig_pinn_workflow.tex}{The full PINN workflow.}

\subsection{Known variants}

The failure modes above motivated a family of variants. Each changes mainly
one ingredient of the recipe of Sections~\ref{sec:pinn-core}
and~\ref{sec:pinn-loss}: the input encoding, the activation, the decomposition
of the domain, the test space of the residual, or the arithmetic precision. The
bookkeeping of Table~\ref{tab:roadmap} therefore applies inside this section
as well.

\begin{itemize}[leftmargin=*]
  \item \textbf{Fourier features.} Embedding the input in a bank of Fourier
    features lets plain training reach high frequencies~\cite{tancik2020};
    Notebook~03 (Section~\ref{sec:nb-fourier}) uses them against the spectral
    bias of Section~\ref{sec:pinn-failures}.
  \item \textbf{Adaptive activation functions.} Layer-wise or neuron-wise
    adaptive activations, with an optional slope-recovery term in the loss,
    accelerate convergence and, under conditions on the initialization and the
    learning rate, keep gradient descent from being attracted to sub-optimal
    critical points~\cite{jagtap2020, jagtap2020slope}.
  \item \textbf{Domain decomposition.} cPINNs partition the domain for
    conservation laws and tailor one network per subdomain, with hyper-parameters
    adjusted from prior knowledge of the solution's regularity~\cite{jagtap2020conservative};
    XPINNs generalize the idea to arbitrary space-time decompositions of
    arbitrary PDEs, replacing one network by several subdomain networks and
    gaining representation and parallelization capacity~\cite{jagtap2020extended}.
    Both return to Section~3: the subdomain method of Section~\ref{sec:subdomain} partitions
    the domain, and these variants partition the trial space with it.
  \item \textbf{Variational PINNs.} VPINNs take the trial space to be the
    neural network and the test space to be a space of polynomials, so the loss
    is the weak form of Section~\ref{sec:galerkin} rather than the strong residual;
    integrating by parts lowers the order of the differential operator and with
    it the regularity demanded of the network~\cite{kharazmi2019vpinns}.
    hp-VPINNs combine this with domain decomposition and high-order test
    functions~\cite{kharazmi2021hpvpinns}. In the language of
    Table~\ref{tab:w}, a VPINN replaces the Dirac test functions of collocation
    by polynomial test functions. Because the test space differs from the trial
    space, it is a Petrov--Galerkin method with a neural trial space.
  \item \textbf{Double-precision training.} Some failure modes, in which the
    residual loss converges while the error stays large, have been traced to
    arithmetic precision rather than to local minima: in single precision
    (FP32), L-BFGS meets its convergence test too early and stalls, and in
    double precision (FP64) a plain PINN solves the same problems without
    these failures~\cite{xu2025fp64}.
\end{itemize}

\subsection{Summary: from classical methods to PINNs}

Table~\ref{tab:summary} places the PINN beside the classical methods.

\begin{table}[htbp]
\centering
\footnotesize
\setlength{\tabcolsep}{4pt}
\begin{tabularx}{\linewidth}{@{}l*{5}{Y}@{}}
\toprule
 & \textbf{Subregion} & \textbf{Collocation} & \textbf{Galerkin} & \textbf{Least squares} & \textbf{PINN}\\
\midrule
Test functions & $\mathbf{1}_{\Omega_k}$ & $\delta(x - x_k)$ & $\phi_i \in V$ &
  $\Lop[\phi_i]$ & $\partial R/\partial\theta_j$, sampled at collocation points\\
Trial space & $V^h$ (linear) & $V^h$ (linear) & $V^h$ (linear) & $V^h$ (linear) &
  $\mathcal{F}_\theta$ (nonlinear in $\theta$)\\
Regularity needed & $\Lop[\ut]$ integrable & $C^2$ & $H^1_0$ (weak form) &
  $H^2$ ($\Lop[\ut] \in L^2$) & $C^2$; smooth activations give $C^\infty$\\
Enforcement & $R = 0$ in subdomain mean & $R = 0$ at points &
  $R \perp V^h$ & $\norm{R}_{L^2}^2 \to \min$ & discrete $\norm{R}^2 \to \min$ (soft)\\
Boundary conditions & In the basis & In the basis & In the space &
  In the basis, or penalty \eqref{eq:ls-bc} & Penalty $\J_b$, or built into the ansatz\\
Solve & Linear system & Linear system & Linear system &
  SPD system for any linear $\Lop$ & Nonconvex optimization\\
Uses data & No & No & No & No & Yes, through $\J_d$\\
\bottomrule
\end{tabularx}
\caption{From classical weighted residual methods to PINNs.}
\label{tab:summary}
\end{table}

\begin{checkquestion}{4}
Consider the loss \eqref{eq:Jfull}.
(a) Set $\lambda_r = 0$ with $\lambda_b, \lambda_d > 0$. What kind of problem
does this reduce to? Is it still ``physics-informed''?
(b) Set instead $\lambda_d = 0$ with $\lambda_r, \lambda_b > 0$. How does this
compare with classical collocation from Section~3.3?
\end{checkquestion}
\begin{answer}
(a) The PDE is absent from the loss. What remains is fitting boundary values
and measurements, which is ordinary regression. The network knows nothing of
the physics. Between data points its behaviour is set by its inductive bias
alone.

(b) This is the standard forward PINN. It shares the pointwise residual with
classical collocation and differs in three ways. The trial space is a nonlinear
network set and not a linear span. Enforcement is soft, by least squares over
many points, and not exact at $N$ points. Boundary conditions are penalized and
not built in, unless the hard-constraint ansatz of Section~5.5 is used. The
closest classical relative is discrete least squares \eqref{eq:dls} with the
boundary penalty of \eqref{eq:ls-bc}: the PINN loss is that functional, and the
only remaining difference is the nonlinear trial space.
\end{answer}

\section{Neural Operators}

A neural operator learns the map from input functions to solutions, so that a
new problem instance costs one forward pass. A PINN, by contrast, solves one
instance per training run.

\subsection{Motivation: from functions to operators}

Sections~2 to~5 solved one instance of a PDE: given $f$ and $g$, find $u$.
Change $f$ and a PINN must be retrained. Design optimization, uncertainty
quantification, and real-time control need the same PDE solved for thousands of
inputs. The object of interest is then the \textbf{solution operator}:
\begin{equation}
  \G: f \mapsto u, \qquad \Lop[u] = f \ \text{in } \Omega, \quad
  u = g \ \text{on } \partial\Omega. \tag{6.1}\label{eq:G}
\end{equation}
$\G$ maps a function to a function. It acts between infinite-dimensional
spaces.

For a linear $\Lop$ with homogeneous boundary data, $\G$ is known in principle.
It is integration against the Green's function $G$:
\[
  u(x) = \int_\Omega G(x,y)\,f(y)\dd{y} .
\]
This formula is worth remembering, because the Fourier neural operator of
Section~6.5 is built from layers of this shape. The harder cases are nonlinear.
They include nonlinear PDEs, and also linear PDEs when the input is a
coefficient. The map from a permeability field $k$ to the pressure solving
$-\nabla\cdot(k\nabla u) = f$ is nonlinear in $k$.

\begin{table}[htbp]
\centering
\begin{tabularx}{\linewidth}{@{}lYYY@{}}
\toprule
 & \textbf{Learns} & \textbf{Input at inference} & \textbf{Cost of a new instance}\\
\midrule
PINN & One function $u_\theta : \R^n \to \R$ & A point $x$ & A full training run\\
Neural operator & The operator $\G_\theta : \mathcal{A} \to \mathcal{U}$ & A function $f$ & One forward pass\\
\bottomrule
\end{tabularx}
\caption{The paradigm shift from learning a function to learning an operator.}
\end{table}

\subsection{The operator learning problem}
\label{sec:op-learning}

Let $\mathcal{A}$ and $\mathcal{U}$ be Banach spaces of input and output
functions, for example $\mathcal{A} = L^2(\Omega)$ for forcings and
$\mathcal{U} = H^1_0(\Omega)$ for solutions when $g = 0$. We seek a parametric map
\begin{equation}
  \G_\theta : \mathcal{A} \to \mathcal{U}, \qquad \theta \in \R^p, \tag{6.2}\label{eq:Gtheta}
\end{equation}
trained on input-output pairs $\{(f^{(i)}, u^{(i)})\}_{i=1}^{N_{\text{train}}}$
produced by a classical solver:
\begin{equation}
  \J(\theta) = \frac{1}{N_{\text{train}}}\sum_{i=1}^{N_{\text{train}}}
  \norm\big{\G_\theta\bigl(f^{(i)}\bigr) - u^{(i)}}_{\mathcal{U}}^2 .
  \tag{6.3}\label{eq:op-loss}
\end{equation}
In practice the norm is evaluated on $M$ grid points:
\begin{equation}
  \norm\big{\G_\theta\bigl(f^{(i)}\bigr) - u^{(i)}}_{\mathcal{U}}^2
  \;\approx\; \frac{1}{M}\sum_{j=1}^{M}
  \abs\big{\G_\theta\bigl(f^{(i)}\bigr)(x_j) - u^{(i)}(x_j)}^2 .
  \tag{6.4}\label{eq:op-loss-disc}
\end{equation}
This is supervised learning. No residual appears in \eqref{eq:op-loss}, and the
physics enters only through the solver that generated the data. Two
consequences deserve emphasis.

First, cost is amortized, not removed. Suppose one solve costs $C_s$, training
needs $N_{\text{train}}$ solves plus a training cost $C_t$, and one inference
costs $C_i \ll C_s$. The surrogate pays off after roughly
\[
  \frac{N_{\text{train}}\,C_s + C_t}{C_s - C_i}
\]
queries. For a one-off simulation it never does.

Second, the surrogate is trustworthy only on inputs resembling the training
distribution. A classical solver has no such restriction. Accuracy on
out-of-distribution inputs must be tested, not assumed.

\subsection{The universal approximation theorem for operators}

The theoretical basis is an operator version of Theorem~\ref{thm:uat}.

\begin{theorem}[Universal approximation for operators \cite{chen1995}]
\label{thm:op-uat}
Let $K$ be a compact subset of $C(\bar{\Omega}_{\mathrm{in}})$ and let
$\G : K \to C(\bar{\Omega}_{\mathrm{out}})$ be a continuous, possibly
nonlinear, operator. Then for any $\varepsilon > 0$ there is a neural
network-based operator $\G_\theta$ such that
\begin{equation}
  \sup_{f \in K}\ \sup_{y \in \bar{\Omega}_{\mathrm{out}}}
  \abs\big{\G_\theta(f)(y) - \G(f)(y)} < \varepsilon. \tag{6.5}\label{eq:op-uat}
\end{equation}
\end{theorem}

Theorem~\ref{thm:uat} approximates maps from $\R^n$ to $\R$.
Theorem~\ref{thm:op-uat} approximates maps between function spaces, using only
finitely many point samples of the input.

The caveats of Section~4.3 apply again, with one addition. Compactness of $K$
is a real restriction: it formalizes the requirement that test inputs resemble
training inputs. The theorem gives no rate, no sample complexity, and no
statement about training.

\subsection{DeepONet: the branch--trunk architecture}
\label{sec:deeponet}

The Deep Operator Network (DeepONet)~\cite{lu2021} turns the construction
behind Theorem~\ref{thm:op-uat} into an architecture with two sub-networks.

The \textbf{branch network} encodes the input function, sampled at $m$ fixed
sensor locations $\{\xi_1,\ldots,\xi_m\} \subset \Omega$:
\begin{equation}
  \bigl[f(\xi_1),\, f(\xi_2),\, \ldots,\, f(\xi_m)\bigr] \in \R^m. \tag{6.6}\label{eq:sensors}
\end{equation}
The \textbf{trunk network} takes a query location $y \in \Omega$. Both output
vectors of length $r$, and the prediction is their inner product:
\begin{equation}
  \G_\theta(f)(y) = \sum_{k=1}^{r}
  b_k\bigl(f(\xi_1),\ldots,f(\xi_m)\bigr)\,t_k(y) + b_0, \tag{6.7}\label{eq:deeponet}
\end{equation}
or, in compact notation,
\begin{equation}
  \G_\theta(f)(y) = \mathbf{b}_\theta\bigl(\mathbf{f}_{\text{sensors}}\bigr)
  \cdot \mathbf{t}_\theta(y) + b_0. \tag{6.8}
\end{equation}

Place \eqref{eq:deeponet} beside \eqref{eq:ansatz}. The trunk outputs $t_k(y)$
are basis functions. The branch outputs $b_k(f)$ are coefficients. The solution
is expanded in a basis, as in Section~3, with two changes: the basis is
learned, and the coefficients come from a network evaluation and not a linear
solve.

The comparison can be sharpened. In the classical method the coefficients are
$\mathbf{c} = \mathbf{A}^{-1}\mathbf{b}$, and $\mathbf{b}$ depends linearly on
$f$ through \eqref{eq:A-sub}, \eqref{eq:A-col} or \eqref{eq:A-gal}. A classical
discretization is therefore already an operator approximation, with a fixed
basis and a linear coefficient map. DeepONet generalizes both parts.

The same comparison exposes a limitation. For any input, the DeepONet output
lies in the span of $r$ fixed trunk functions. It is a linear reduced basis of
dimension $r$, the same structure as proper orthogonal decomposition. Problems
whose solutions are poorly captured by a low-dimensional linear space, such as
moving sharp fronts in advection-dominated transport, need a large $r$ or a
modified architecture.

\subsection{Fourier neural operator (FNO)}
\label{sec:fno}

The Fourier neural operator~\cite{li2021} composes layers that each resemble
the Green's function formula of Section~6.1. The input is first lifted
pointwise to $d_v$ channels. Each layer then applies
\begin{equation}
  v^{(\ell+1)}(x) = \sigma\Bigl( W^{(\ell)}\,v^{(\ell)}(x)
  + \bigl(\mathcal{K}^{(\ell)} v^{(\ell)}\bigr)(x) + b^{(\ell)} \Bigr),
  \tag{6.9}\label{eq:fno-layer}
\end{equation}
where $W^{(\ell)}$ is a pointwise linear map and $\mathcal{K}^{(\ell)}$ is an
integral kernel operator. A final pointwise map projects back to the output
dimension.

A general kernel integral costs $O(M^2)$ on $M$ grid points:
\[
  (\mathcal{K}v)(x) = \int_\Omega \kappa(x,y)\,v(y)\dd{y} .
\]
FNO restricts the kernel to be translation-invariant,
$\kappa(x,y) = \kappa(x-y)$. The integral is then a convolution, and by the
convolution theorem it is a pointwise product in Fourier space:
\begin{equation}
  \bigl(\mathcal{K}^{(\ell)} v^{(\ell)}\bigr)(x)
  = \mathcal{F}^{-1}\Bigl[ R^{(\ell)} \cdot \mathcal{F}\bigl[v^{(\ell)}\bigr] \Bigr](x).
  \tag{6.10}\label{eq:fno-kernel}
\end{equation}
The learnable tensor $R^{(\ell)}$ holds a $d_v \times d_v$ complex matrix for
each retained mode: in one dimension
$R^{(\ell)} \in \mathbb{C}^{d_v \times d_v \times k_{\max}}$, and in $n$
dimensions about $k_{\max}^n$ modes are kept (for real fields in two dimensions
the usual implementation keeps both signs of one wavenumber, $2k_{\max}^2$
modes). With
the FFT the layer costs $O(M \log M)$. The kernel is learned directly in
Fourier space and never formed in physical space.

\deckfigure{fig_fno_kernel.tex}{What the FNO integral computes.}

Readers with a spectral methods background will see the layer as a learned
Fourier multiplier. For zero-mean data on a periodic domain, the inverse
Laplacian is the multiplier $1/\abs{k}^2$ for $k \neq 0$, so a single linear FNO
layer can represent the Poisson solution operator exactly on the retained
modes. The nonlinearity $\sigma$ and the stacking of layers extend this to
nonlinear operators, and $W^{(\ell)}$ supplies the local, non-convolutional
part.

Three practical points qualify the description.
\begin{itemize}[leftmargin=*]
  \item \textbf{Truncation at $k_{\max}$.} Keeping only the lowest modes makes
    the parameter count independent of the grid and acts as a low-pass
    regularizer on the integral path. The output is not band-limited, though,
    because $W^{(\ell)}$ and $\sigma$ act pointwise and $\sigma$ generates
    higher frequencies.
  \item \textbf{Discretization invariance.} The parameters are attached to
    Fourier modes and not to grid points. A model trained on one grid can be
    evaluated on a finer one. This is a property of the
    architecture~\cite{kovachki2023}. Accuracy at the new resolution still has
    to be checked.
  \item \textbf{Grid and periodicity.} The FFT needs uniformly spaced samples
    and implicitly treats the data as periodic. Non-periodic problems are
    handled by padding. Irregular geometries need a mapping to a regular grid
    or a different operator architecture.
\end{itemize}

\deckfigure{fig_operator_learning.tex}{Operator learning at a glance.}

\subsection{Comparison: PINNs vs.\ neural operators}

\begin{table}[htbp]
\centering
\small
\begin{tabularx}{\linewidth}{@{}lYYY@{}}
\toprule
 & \textbf{PINN} & \textbf{DeepONet} & \textbf{FNO}\\
\midrule
Learns & One function $u_\theta$ & Operator $\G_\theta: f \mapsto u$ & Operator $\G_\theta: f \mapsto u$\\
Training signal & PDE residual at collocation points & Solver-generated pairs & Solver-generated pairs\\
Needs a classical solver & No & Yes & Yes\\
New $f$ at inference & Retrain & One forward pass & One forward pass\\
Physics enforcement & In the loss ($\J_r$) & Through data; optional residual term & Through data; optional residual term\\
Input discretization & Mesh-free points & $m$ fixed sensors $\{\xi_i\}$ & Uniform grid (FFT)\\
Output discretization & Any point $x$ & Any point $y$, via the trunk & The input grid, or a refined one\\
Theoretical basis & Weighted residuals; Theorem~\ref{thm:uat} & Theorem~\ref{thm:op-uat}~\cite{chen1995} & Universal approximation for FNO~\cite{kovachki2021}\\
\bottomrule
\end{tabularx}
\caption{PINNs, DeepONet and FNO compared.}
\label{tab:comparison}
\end{table}

\subsection{Physics-informed neural operators}
\label{sec:pino}

The supervised loss \eqref{eq:op-loss} and the residual loss of Section~5 can
be combined. The physics-informed neural operator (PINO)~\cite{li2024}
minimizes
\begin{equation}
\begin{split}
  \J_{\text{PINO}}(\theta) ={}&
  \underbrace{\frac{1}{N_{\text{train}}} \sum_{i=1}^{N_{\text{train}}}
  \norm\big{\G_\theta(f^{(i)}) - u^{(i)}}^2}_{\text{data loss, as in (6.3)}}\\
  &+ \lambda_r \underbrace{\frac{1}{N_{\text{train}}} \sum_{i=1}^{N_{\text{train}}}
  \frac{1}{N_r} \sum_{j=1}^{N_r}
  \abs\Big{\Lop\bigl[\G_\theta(f^{(i)})\bigr](x_j) - f^{(i)}(x_j)}^2}_{\text{PDE residual loss: collocation on the operator output}} .
\end{split}
\tag{6.11}\label{eq:pino}
\end{equation}
The first term is the data loss of \eqref{eq:op-loss}. The second is the
collocation residual of \eqref{eq:Jr}, applied to the operator's output and
averaged over inputs.

The residual term needs no solution data. It can be evaluated on inputs $f$ for
which no solve was ever run, and at a finer resolution than the training data,
so it extends training beyond the labelled set at the cost of residual
evaluations only. This is the sense in which the physics acts as a regularizer
and can reduce the number of solver runs.

The spatial derivatives in the residual are obtained by automatic
differentiation for a DeepONet trunk, and by spectral or finite-difference
differentiation on the grid for an FNO. A trained operator can also be refined
at test time for one specific input by minimizing its residual alone, which is
a PINN initialized from the operator's prediction.

\deckfigure{fig_pino_scheme.tex}{The PINO scheme.}

The chain from Section~2 to here is
\[
  \text{weighted residuals} \to \text{collocation} \to \text{neural ansatz}
  \to \text{PINN} \to \text{neural operator} \to \text{PINO}.
\]
The residual of \eqref{eq:residual} is still present in \eqref{eq:pino}: it
never left.

\begin{checkquestion}{5}
(a) In DeepONet \eqref{eq:deeponet}, the branch outputs coefficients $b_k(f)$
and the trunk outputs basis functions $t_k(y)$. Compare this structure with the
classical approximation \eqref{eq:ansatz}. What is fixed and what is learned in
each case?
(b) Why does FNO require a uniform grid, while DeepONet does not (for the
trunk)? What property of the FFT creates this constraint?
\end{checkquestion}
\begin{answer}
(a) In \eqref{eq:ansatz} the basis functions are chosen in advance and never
change. The coefficients are found by a linear solve, and they must be
recomputed for every new $f$. In \eqref{eq:deeponet} the basis functions $t_k$
are learned by the trunk during training and fixed afterwards. The coefficients
$b_k(f)$ are produced by the branch for any input, with no solve.

\begin{center}
\begin{tabularx}{\linewidth}{@{}lYY@{}}
\toprule
 & \textbf{Classical (3.1)} & \textbf{DeepONet (6.7)}\\
\midrule
Basis functions & $\phi_j(x)$, chosen a priori & $t_k(y)$, learned by the trunk\\
Coefficients & $\mathbf{c} = \mathbf{A}^{-1}\mathbf{b}$, linear in $f$ & $b_k(f)$, nonlinear in $f$, from the branch\\
New input $f$ & Solve the system again & One forward pass\\
\bottomrule
\end{tabularx}
\end{center}

(b) The spectral convolution \eqref{eq:fno-kernel} is computed with the FFT,
which assumes uniformly spaced samples. That uniform structure is what yields
the $O(M \log M)$ cost. On scattered points one would need a non-uniform FFT,
which is slower and approximate. The DeepONet trunk is an ordinary network of
the coordinate $y$, so it can be evaluated at any point. The DeepONet branch is
the constrained side: it expects the input at the same $m$ sensors used in
training.
\end{answer}

\section{Hands-on Examples}
\label{sec:handson}

Eight notebooks, preceded by a short JAX primer, take the ideas of Sections~4
to~6 from a one-dimensional curve fit to operator learning. Each builds on the
one before, usually by changing one ingredient, so they are best worked through
in order; notebooks~04 and~08 change several things at once, and say so at
their start. A reader short of time can run notebooks~01, 02, 04 and~06.

The notebooks are in the course repository: 

\url{\pbmlrepo}. 

\par
They are written
in JAX, Flax and Optax, need Python~3.12, and run on a laptop CPU; no GPU is
needed. With \href{https://docs.astral.sh/uv/}{\texttt{uv}} installed\footnote{on macOS
or Linux: \texttt{curl -LsSf https://astral.sh/uv/install.sh | sh}}, the commands
\begin{verbatim}
git clone https://github.com/romulomontalvao/pbml
cd pbml
uv sync
uv run jupyter lab notebooks/
\end{verbatim}
install the exact library versions used here (and Python~3.12 itself, if
needed) and open the notebooks. Each notebook is also stored as a plain Python
script and can be opened on Google Colab, where its first cell installs the
libraries. The numbers quoted below are generated from the saved runs
(\texttt{scripts/run\_all.py}), except for a few runs described as not
included in the notebooks; a rerun on other hardware will differ slightly.
Notebooks~00 to~04 each take about a minute or less and notebook~05 about five
minutes. Notebooks~06 and~08 take about ten minutes and notebook~07 about
fifteen, most of it spent repeating the training from two other initializations;
a flag at the top of that step switches it off.

\begin{table}[htbp]
\centering
\small
\begin{tabularx}{\linewidth}{@{}l>{\raggedright\arraybackslash}p{4.45cm}YYl@{}}
\toprule
\textbf{Sec.} & \textbf{Notebook} & \textbf{Problem} & \textbf{What is learned} & \textbf{Theory}\\
\midrule
7.1 & \texttt{00\_jax\_primer} & JAX basics, ending with a small regression & The training skeleton & 4.2\\
7.2 & \texttt{01\_toy\_supervised} & Fit $u = \sin(6x)$ on $[0,6]$ from 8 samples & One function, from data alone & 4.2\\
7.3 & \texttt{02\_toy\_physics\_informed} & Same, plus $du/dx = 6\cos(6x)$ & One function, from data and physics & 5.1--5.5\\
7.4 & \texttt{03\_toy\_fourier\_features} & $u = \sin(30x)$, with Fourier features & One high-frequency function & 5.5\\
7.5 & \texttt{04\_helmholtz\_forward} & 2D Helmholtz equation, forward problem & One function, from physics alone & 5.1--5.5\\
7.6 & \texttt{05\_helmholtz\_inverse} & Same, with $k^2$ unknown and 64 sensors & The solution and $k^2$ & 5.2, 5.4\\
7.7 & \texttt{06\_helmholtz\_deeponet} & A family of forcings, operator $q \mapsto u$ & The solution operator, from solutions & 6.1--6.4\\
7.8 & \texttt{07\_helmholtz\_pi\_deeponet} & The same family & The solution operator, from the equation & 6.4, 6.7\\
7.9 & \texttt{08\_helmholtz\_fno} & The same family, on grids & The solution operator, on a grid & 6.2, 6.5\\
\bottomrule
\end{tabularx}
\caption{The hands-on notebooks, in increasing order of complexity.}
\label{tab:notebooks}
\end{table}

\subsection{A common code skeleton}

Notebook \texttt{00\_jax\_primer} is a short introduction to JAX for readers who
have not used it. It covers the pieces the later notebooks rely on:
\texttt{grad}, including nested \texttt{grad} for second derivatives;
\texttt{vmap}; \texttt{jit}; explicit random keys; and parameters stored as
nested collections of arrays (pytrees). It ends with the training skeleton described
below. The notebook's order follows the JAX tutorial of the TRIPODS Winter
School~\cite{tripods2022}; its code is new. The University of Amsterdam deep
learning tutorials~\cite{lippe2024uvadlc} are a longer, gentler introduction to
JAX and Flax, with notebooks that train complete networks.

The notebooks that follow share one structure, so the skeleton is worth reading
once with care.
\begin{itemize}[leftmargin=*]
  \item \textbf{Network.} A Flax multilayer perceptron with $\tanh$
    activations and Glorot normal initial weights (random, with a variance
    scaled to the layer widths so that signals neither grow nor vanish through
    the layers). Its inputs are first
    rescaled to $[-1, 1]$, so that the first layer does not start in the flat,
    saturated part of $\tanh$.
  \item \textbf{Optimizer.} Optax Adam with a learning rate that starts at
    $10^{-3}$ and decays: along a cosine schedule, which falls smoothly to
    almost zero at the last step, in notebooks~04 and~05, and exponentially in
    the others.
  \item \textbf{Training step.} A \texttt{jit}-compiled function that evaluates
    the loss and its gradient with respect to the parameters through
    \texttt{value\_and\_grad}, then updates the parameters.
  \item \textbf{Evaluation.} \texttt{vmap} evaluates the network over many
    points at once. Accuracy is the relative $L^2$ error
    $\norm{u_\theta - u}_2 / \norm{u}_2$ against the exact solution, computed
    on a fine grid (for the FNO, on its own grid).
\end{itemize}
The DeepONets of notebooks~06 and~07 are two such networks, a branch and a
trunk. The FNO of notebook~08 is the one exception: it acts on fields on a grid,
through Fourier layers with GELU activations (Section~\ref{sec:nb-fno}).
The physics-informed notebooks compute the residual with \texttt{jax.grad}
taken with respect to the input coordinates, inside a loss that is then
differentiated with respect to the parameters. This is the double use of
automatic differentiation described in Section~5.3.

\subsection{Supervised regression (\texttt{01\_toy\_supervised})}
\label{sec:nb-supervised}

The network sees only data, and it fits them perfectly while getting the
function wrong. The task is to learn $u(x) = \sin(6x)$ on $[0, 6]$ from 8
measurements spaced $h = 0.8$ apart~\cite{bu2021}. The network has 2 hidden
layers of 32 neurons (1,153 parameters for 8 measurements), and the loss is the
mean squared misfit at the measurements, minimized for 20,000 steps. Accuracy is
the relative $L^2$ error on a grid of 1,001 points over $[0, 6]$; predicting
zero everywhere gives an error of 1.

The training loss falls to about $\resSupFinalLoss$, while the error rises from
about 1 at initialization, where the network outputs nearly zero, to
$\resSupRelErr$. The measurements are aliased. The period of $\sin(6x)$ is
$\pi/3 \approx 1.05$, so $h = 0.8$ gives fewer than the two measurements per
period that the sampling theorem requires (a sinusoid is determined by its
samples only if there are more than two per period, $h < \pi/6 \approx 0.52$), and the 8
values are also exactly the samples of the slower sinusoid
$\sin\bigl((6 - 2\pi/h)\,x\bigr) = -\sin(1.854\,x)$. The network, with its
preference for smooth, slowly varying functions, learns this alias (Figure~\ref{fig:nb-supervised}a): its relative
distance from it is $\resSupAliasErr$. Two unrelated sinusoids of equal amplitude
are about $\sqrt{2}$ apart in this error measure, which explains the value above
1. This is Check Question~4(a) in practice: without the physics, the behavior
between measurements is set by the inductive bias alone.

The notebook then repeats the training with denser measurements that include
both ends of the interval, from 5 initializations per spacing, with a cubic
spline through the same points as a classical baseline. Sampling just above the
Nyquist rate is not enough: at $h = 0.4$ the median error is $\resSupHalfMed$
(range $\resSupHalfMin$ to $\resSupHalfMax$), close to the spline's
$\resSupHalfSpline$. The sampling theorem guarantees uniqueness among
band-limited functions, not accuracy from a few samples on a finite interval.
Both methods need the usual 5 to 10 points per wavelength: at $h = 0.1$ the
median error is $\resSupTenthMed$, against $\resSupTenthSpline$ for the spline.
For interpolating clean one-dimensional data a classical method is hard to
beat; the network earns its place once information a spline cannot use, such
as a differential equation, enters the loss.

\handsonfigure{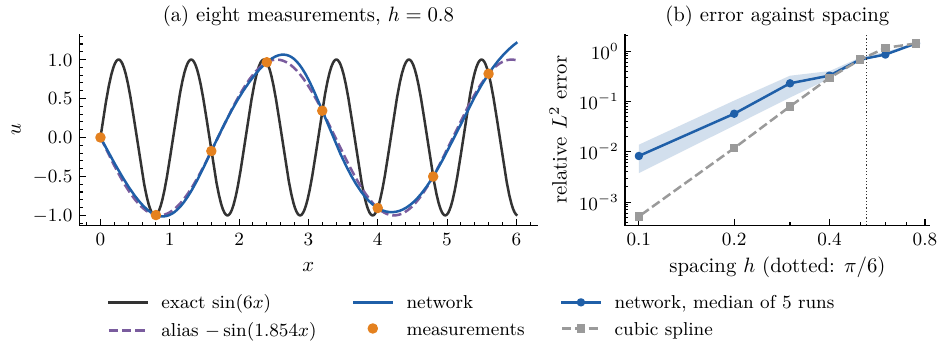}{Supervised regression on eight measurements
(notebook~01). (a) The network fits the measurements and learns their alias,
not $\sin(6x)$. (b) Relative $L^2$ error against the measurement spacing:
median and range over five initializations, with a cubic spline for comparison;
the dotted line marks the sampling limit $h = \pi/6$.}{fig:nb-supervised}

\paragraph{Try this.}
\begin{enumerate}[leftmargin=*]
  \item Compute the alias frequency $\abs{6 - 2\pi/h}$ for $h = 0.6$ and check
    that the network trained at that spacing follows it.
  \item Add Gaussian noise with standard deviation 0.05 to the measurements at
    $h = 0.1$ and check whether the network, and the spline, fit the noise.
  \item Widen the network to 64 or 128 neurons at $h = 0.8$. A larger network
    fits the 8 measurements just as well; check whether it is any less wrong
    between them.
\end{enumerate}

\subsection{Adding the physics (\texttt{02\_toy\_physics\_informed})}
\label{sec:nb-pinn-toy}

Adding the differential equation reduces the error by about three orders of
magnitude, with the same network and the same 8 measurements. The residual is
$R = du_\theta/dx - 6\cos(6x)$, computed with \texttt{jax.grad} at 101 evenly
spaced collocation points on $[0, 6]$, about 17 per period. The loss is
$\J = \lambda_d\,\J_d + \lambda_r\,\J_r$, the PINN loss \eqref{eq:Jfull} with
$\lambda_d = 20$, $\lambda_r = 1$ and no boundary term; the measurements play
that role here. The equation can be integrated by hand; it was chosen so that
the answer is known, and the method does not use that fact.

The relative $L^2$ error falls to $\resPIRelErr$, and this time it falls together
with the loss (Figure~\ref{fig:nb-pinn-toy}). This run starts from a different
initialization from the sweep below, and a favorable one: the sweep's three runs
at the same weight end at $10^{-3}$ or above. The equation fixes the derivative everywhere, so it determines
$u$ up to a constant of integration, and the measurements fix the constant.
Since the right-hand side does not involve $u$, the problem is really the
initial value problem $u' = 6\cos(6x)$, $u(0) = 0$, and the measurement at
$x = 0$ alone would suffice.

The weight of 20 follows a common heuristic: start the weighted terms at similar
sizes. For the untrained network the residual term is $\resPIInitRes$ and the
data term $\resPIInitData$; their ratio is set mostly by the units of the two
terms. The optimizer, however, sees gradients,
and at initialization the gradient norm of $\J_d$ ($\resPIGradData$) already
exceeds that of $\J_r$ ($\resPIGradRes$). A sweep over $\lambda_d$, each value from three
initializations, bears this out: the median error is $\resPIWeightOneMed$ for $\lambda_d = 1$,
$\resPIWeightTwentyMed$ for $\lambda_d = 20$ and $\resPIWeightHundredMed$ for
$\lambda_d = 100$. Balancing the sizes of the loss terms is not a reliable
guide; the loss imbalance of Section~5.5 is a statement about gradients. The
later notebooks keep a weight of 20 on the data or boundary term, the
size-balancing choice, for continuity; Section~\ref{sec:nb-helmholtz-forward}
shows a better remedy for the boundary term.

\handsonfigure{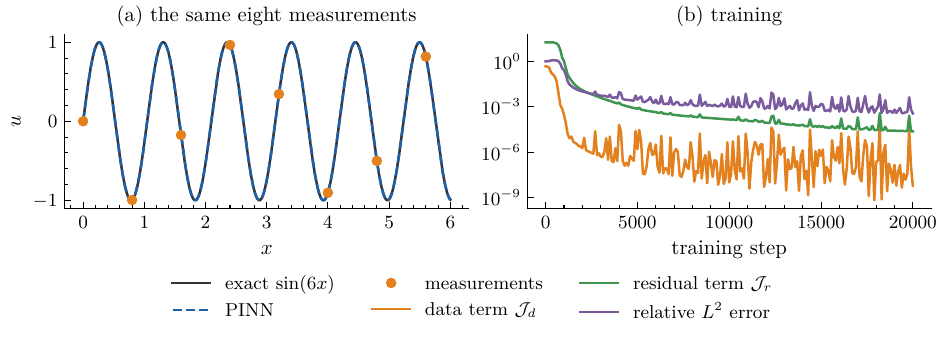}{The same eight measurements with the residual of
$u' = 6\cos(6x)$ in the loss (notebook~02). (a) The PINN recovers $\sin(6x)$.
(b) The two loss terms and the relative $L^2$ error during training.}{fig:nb-pinn-toy}

\paragraph{Try this.}
\begin{enumerate}[leftmargin=*]
  \item Use 51, 31 and 21 collocation points and find how many points per
    period the residual needs.
  \item Keep a single measurement, at $x = 0$ and then at $x = 3$. Which location
    gives the smaller error, and why?
  \item Remove the data term ($\lambda_d = 0$). Which constant does the network
    pick, and does the residual reach the same level from every initialization?
\end{enumerate}

\subsection{High frequencies and Fourier features (\texttt{03\_toy\_fourier\_features})}
\label{sec:nb-fourier}

Notebook~03 raises the frequency to $u = \sin(30x)$, with $du/dx = 30\cos(30x)$,
and keeps the 8 measurements; the residual uses 201 collocation points, about 7
per period. The measurements are now hopelessly aliased (at $x = 0.8k$ they read
$\sin 24k$), so, as in the previous notebook, they only fix the constant of
integration, and the frequency must come from the residual. The plain network
fits the 8 measurements within a few hundred steps, but its residual stays large
and the error ends at $\resFFRelErrNoFF$, no better than predicting $u = 0$
(Figure~\ref{fig:nb-fourier}a). A
larger plain network (4 layers of 64 neurons, $\resFFParamsWide$ parameters)
reaches only $\resFFRelErrWide$. The network can represent the oscillation; it
just takes gradient descent a very long time to get there. This is the spectral
bias of Section~5.5~\cite{rahaman2019}.

The remedy of~\cite{tancik2020} maps the rescaled input $s \in [-1, 1]$ to the 32
features $[\cos(\omega_k s), \sin(\omega_k s)]_{k=1}^{16}$ and feeds them to the multilayer
perceptron. The 16 trainable frequencies $\omega_k$ are drawn initially from a normal
distribution with standard deviation $\sigma$. The network has 2,161 parameters,
most of the increase being in the first hidden layer, which now receives 32
features instead of one input. With the same number of training steps the error
falls to $\resFFRelErr$.

The scale $\sigma$ matters, and the frequencies hardly move during training
(for $\sigma = 10$ the largest $\abs{\omega_k}$ goes from $\resFFOmegaInit$ to
$\resFFOmegaFinal$), so it
must be chosen well from the start. In the rescaled variable the solution has
angular frequency 90. Over three initializations the median error is
$\resFFScaleTwoMed$ for $\sigma = 2$, $\resFFScaleFiveMed$ for $\sigma = 5$,
$\resFFScaleTenMed$ for $\sigma = 10$ and $\resFFScaleTwentyMed$ for $\sigma = 20$,
then rises again to $\resFFScaleFiftyMed$ for $\sigma = 50$ and
$\resFFScaleHundredMed$ for $\sigma = 100$ (Figure~\ref{fig:nb-fourier}b). None of the good scales approaches 90:
the hidden layers build the oscillation by combining features. Too large a scale
produces features that the collocation points barely resolve, with two or three
points per period, and the residual is then small at the points but
uncontrolled between them, the aliasing of
Section~\ref{sec:nb-supervised} in a new guise. For this problem a good choice is
$\sigma$ around a tenth to a fifth of the solution's frequency in the rescaled
variable.

\handsonfigure{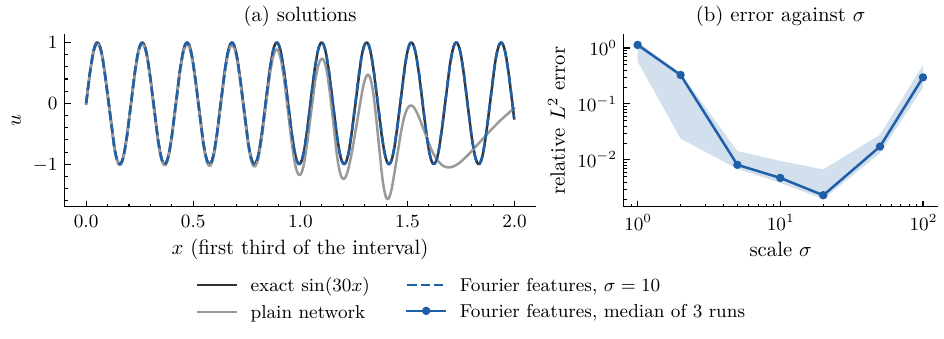}{High frequencies (notebook~03). (a) For
$u = \sin(30x)$ the plain network fails, while the network with Fourier features
of scale $\sigma = 10$ follows the solution (shown on $[0, 2]$). (b) Relative
$L^2$ error against the scale $\sigma$: median and range over three
initializations.}{fig:nb-fourier}

\paragraph{Try this.}
\begin{enumerate}[leftmargin=*]
  \item Freeze the frequencies $\omega_k$ and compare with trainable ones at
    $\sigma = 2$ and $\sigma = 10$.
  \item At $\sigma = 100$, double the number of collocation points. Does the
    noisy fit go away?
  \item Use the network with Fourier features on the slowly varying $\sin(6x)$
    of the previous notebook. Does the embedding help or hurt?
\end{enumerate}

\subsection{Two-dimensional Helmholtz, forward problem (\texttt{04\_helmholtz\_forward})}
\label{sec:nb-helmholtz-forward}

This is the first complete PINN: a second-order PDE in two dimensions, with
boundary conditions and no data. The problem is
\[
  \Delta u + k^2 u = q \ \text{ in } [-1,1]^2, \qquad u = 0 \ \text{ on } \partial\Omega,
  \qquad k = 1,
\]
and the exact solution $u = (x + y)\sin(\pi x)\sin(\pi y)$~\cite{jagtap2020} is
manufactured, as when verifying a CFD or finite-element code: the forcing
$q = \Delta u + k^2 u$ is computed by automatic differentiation, so there is no
formula to derive or mistype. The Dirichlet eigenvalues of $-\Delta$ on the
square are $\frac{\pi^2}{4}(m^2 + n^2)$, the smallest being $\pi^2/2$; with
$k^2 = 1$ below it the problem has a unique solution. The network has 4 hidden
layers of 32 neurons (3,297 parameters). Three things are new.
\begin{itemize}[leftmargin=*]
  \item \textbf{Second derivatives.} The Laplacian needs $u_{xx}$ and $u_{yy}$,
    obtained by nesting \texttt{grad} twice. This is the expensive step of the
    pipeline in Section~5.3.
  \item \textbf{Random collocation.} A sampler draws 256 fresh, uniformly
    distributed points at every step. Each step's residual term is then a Monte
    Carlo estimate of the mean squared residual in \eqref{eq:Jr}, and no part of
    the domain is systematically missed.
  \item \textbf{Boundary term.} The same random coordinates are reused on the
    four edges, and the boundary condition enters as a penalty:
    $\J = 20\,\J_b + \J_r$.
\end{itemize}
The learning rate follows a cosine schedule that decays to almost zero. With the
slow exponential decay of the earlier notebooks, the noisy gradients of random
batches keep the error fluctuating noticeably until the last step. After
20,000 steps the relative $L^2$ error is $\resFwdRelErr$, and between
$\resFwdSeedMin$ and $\resFwdSeedMax$ over three initializations. The largest
pointwise error, $\resFwdBoundary$, equals the largest value of $u_\theta$ on the
boundary: the penalty enforces the boundary condition only approximately, and
that is where most of the error comes from (Figure~\ref{fig:nb-helmholtz-forward}).

\handsonfigure{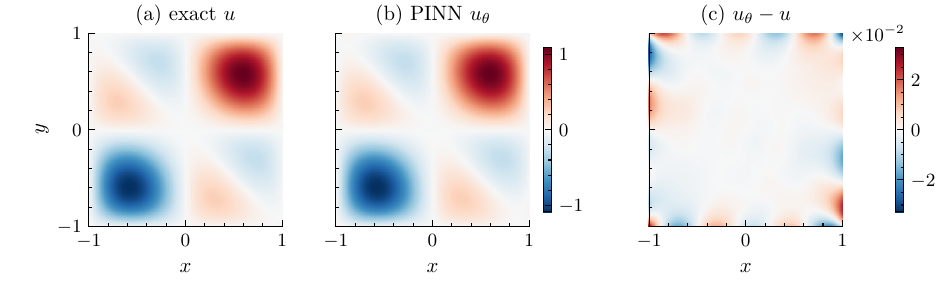}{Forward Helmholtz problem (notebook~04). (a)
Exact solution, (b) PINN prediction and (c) error $u_\theta - u$, in the same colors as the solution. The error is largest on the
boundary, where the condition is imposed only by a penalty.}{fig:nb-helmholtz-forward}

\paragraph{Try this.}
\begin{enumerate}[leftmargin=*]
  \item Impose the boundary condition exactly with
    $u_\theta = (1 - x^2)(1 - y^2)\,\mathcal{N}(x, y; \theta)$, drop $\J_b$
    (Section~5.5), and compare with the penalty version for $\lambda_b$ = 1, 20
    and 100.
  \item After the Adam phase, continue with a few hundred steps of L-BFGS
    (\texttt{optax.lbfgs}) on a fixed set of at least 2,000 collocation points;
    fewer points will be overfitted.
  \item Raise $k$ to 4 or 6; the forcing follows automatically. Avoid
    $k^2 = \frac{\pi^2}{4}(m^2 + n^2)$, where the solution is not unique;
    $k = 5$, 7 and 8 are all within 0.4 of such a value.
\end{enumerate}

\subsection{Two-dimensional Helmholtz, inverse problem (\texttt{05\_helmholtz\_inverse})}
\label{sec:nb-helmholtz-inverse}

The equation and forcing are those of the previous section, but $k^2$ is now
unknown (its true value is 1), and the solution is measured by 64 sensors on a
fixed $8 \times 8$ grid inside the domain. Turning the forward PINN into an
inverse solver takes one change: $k^2$ becomes a trainable parameter, one more
entry of $\theta$ (Section~5.4), with an initial guess drawn at random in
$[0, 3)$ ($\resInvKInit$ in the saved run). The collocation points are still
drawn afresh at every step; the sensors never move.

Acting on the lesson of the forward problem, we build the boundary condition
into the field, $u_\theta = (1 - x^2)(1 - y^2)\,\mathcal{N}(x, y; \theta)$, which
vanishes on the edges for any weights (Section~5.5). The loss is
$\J = 20\,\J_d + \J_r$, an instance of \eqref{eq:Jfull} without a boundary term,
and the residual $\Delta u_\theta + k^2 u_\theta - q$ contains the trainable
$k^2$. After 40,000 steps with a cosine learning-rate schedule the estimate is
$k^2 = \resInvK$ and the relative $L^2$ error of the field is $\resInvRelErr$
(Figure~\ref{fig:nb-helmholtz-inverse}).

The sensors are indispensable. For every $k^2$ that is not an eigenvalue of
$-\Delta$, the equation and the boundary condition have exactly one solution, so
without data every $k^2$ allows a zero residual and nothing in the loss singles
out the true one. The readings are also only weakly sensitive to $k^2$. In the
sine basis that diagonalizes the Dirichlet Laplacian, a mode with eigenvalue
$\mu$ has amplitude $\hat q/(k^2 - \mu)$, so changing $k^2$ by $\delta$ changes
it by the fraction $\delta/(\mu - k^2)$. This solution has about half its energy
in modes with $\mu = 5\pi^2/4 \approx 12.3$ and half with
$\mu = 13\pi^2/4 \approx 32.1$; overall, changing $k^2$ by $\delta$ changes the
field by about $\delta/16$ (an expansion of the exact solution in this basis,
not part of the notebook). Small errors elsewhere are therefore amplified about
fifteenfold in $k^2$. The bias
above is an example: a field error of $\resInvRelErr$ becomes an error of about
1\% in $k^2$. With the plain network and a boundary penalty, as in the forward
notebook, field errors of 0.7 to 1.6\% turn into $k^2$ between
$\resInvKSoftMin$ and $\resInvKSoftMax$, depending on the initialization:
errors of 4 to 15\%. The estimate would turn these field errors into $k^2$
errors of about 10 to 25\%: the same order, but larger than observed, because
it treats the whole field error as if it came from $k^2$, while the penalty
error sits mostly on the boundary. Either way, an
error in the forward model becomes a bias in the inferred parameter.

Where the sensors sit matters more than how many there are. With exact readings,
a $3 \times 3$ grid gives $k^2 = \resInvKCoarse$, but 3 sensors on the diagonal
$x + y = 0$ give $\resInvKDiag$: the problem is antisymmetric about that line, so
the solution vanishes there for every $k^2$ and the readings carry no
information about it. With 5\% Gaussian noise on the readings, five noise draws
give $k^2$ between $\resInvKNoiseFineMin$ and $\resInvKNoiseFineMax$ with 64
sensors, and between $\resInvKNoiseCoarseMin$ and $\resInvKNoiseCoarseMax$ with
9: the low sensitivity lets noise of a few percent overwhelm the signal.

\handsonfigure{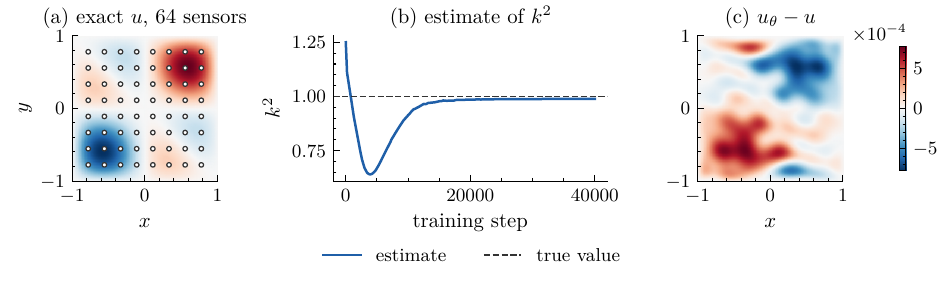}{Inverse Helmholtz problem (notebook~05).
(a) Exact solution and the fixed $8 \times 8$ grid of sensors. (b) The estimate
of $k^2$ during training. (c) Error $u_\theta - u$ of the field, with the boundary
condition imposed exactly.}{fig:nb-helmholtz-inverse}

\paragraph{Try this.}
\begin{enumerate}[leftmargin=*]
  \item Remove the sensors ($\lambda_d = 0$). Every $k^2$ is then a minimizer;
    watch what the optimizer does with it.
  \item Repeat the noisy runs with 1\% and 10\% noise and record how the
    scatter of $k^2$ depends on the noise level.
  \item Build $q$ with $k^2 = 10$, then with $k^2 = 12$, close to the eigenvalue
    $5\pi^2/4 \approx 12.3$, keeping the initial guess in $[0, 3)$.
\end{enumerate}

Each new forcing or coefficient still costs a full training run. The remaining
notebooks learn the map from forcing to solution once, for a whole family of
forcings.

\subsection{Operator learning with DeepONet (\texttt{06\_helmholtz\_deeponet})}
\label{sec:nb-deeponet}

Notebook~06 learns the solution operator $q \mapsto u$ of
$\Delta u + u = q$ with $u = 0$ on the boundary, so a new forcing costs one
forward pass. The training pairs come from a family of manufactured solutions,
\[
  u_c(x,y) = \qty(c_0 + c_1 x + c_2 y + c_3 xy + c_4 x^2 + c_5 y^2)
  \sin(\pi x)\,\sin(\pi y), \qquad c \in \R^6,
\]
with coefficients drawn from a standard normal distribution and
$q_c = \Delta u_c + u_c$ obtained by automatic differentiation. The problem of
notebooks~04 and~05, called the notebook-04 problem below, is the member
$c = (0, 1, 1, 0, 0, 0)$. There are 1,000 training and 200 test forcings, and
the exact solutions stand in for a classical solver's output
(Section~\ref{sec:op-learning}). The family is deliberately easy, so that every
error can be measured against an exact answer. The three operator notebooks use
the same coefficients, so they are compared on the same test forcings.
\begin{itemize}[leftmargin=*]
  \item \textbf{Branch.} The forcing $q$ at a $16 \times 16$ grid of sensors
    (256 values, as in \eqref{eq:sensors}), divided by its standard deviation
    over the training set, through 4 hidden layers of 64 neurons.
  \item \textbf{Trunk.} The point $(x, y)$, through 4 hidden layers of 64
    neurons.
  \item \textbf{Output.} The inner product \eqref{eq:deeponet} of the two
    64-dimensional outputs, plus a bias: 49,921 parameters in total. The trunk
    can be read as 64 learned basis functions on the square, and the branch as
    the coefficients of the solution in that basis.
  \item \textbf{Training.} 64 forcings per batch with 256 random points each,
    mean squared error as in \eqref{eq:op-loss}, no PDE residual, 20,000
    steps.
\end{itemize}
Over the 200 unseen test forcings the relative $L^2$ error on a
$101 \times 101$ grid has a mean of $\resDONMean$ and a maximum of
$\resDONMax$. Two more trainings from other initializations give mean errors
between $\resDONSeedMin$ and $\resDONSeedMax$; the other numbers in this section
come from the first run. The notebook-04 problem, also never seen in
training, is predicted with a relative error of $\resDONOrig$, compared with
about 1\% for the PINN of Section~\ref{sec:nb-helmholtz-forward}.
Predicting all 200 solutions takes $\resDONTime$~ms, after a one-off training
of $\resDONTrainTime$~s, an order of magnitude more than the PINN run of notebook~04; learning an operator
pays off when it is used many times (Section~\ref{sec:op-learning}).

Two baselines put these numbers in context. First, the family is easy: $u_c$
and $q_c$ depend linearly on $c$, so the forcings fill a six-dimensional linear
space, and a linear least-squares fit from the 256 sensor values to the
solution reaches a mean test error of $\resDONLsq$. The DeepONet's error is
therefore not a limit of the information in the data, but comes from
training, from the finite training set and from a $\tanh$ branch that cannot
represent a linear map exactly; the example shows the machinery, not a hard
operator. Second, outside the family both fail. With
coefficients three times larger than in training, the linear fit stays exact
while the DeepONet's mean error grows to $\resDONXThree$: its branch is a
nonlinear network whose $\tanh$ units saturate, so tripling $q$ does not triple
the output. For a forcing whose solution is not in the family, such as that of
$u = x^3\sin(\pi x)\sin(\pi y)$, the errors are $\resDONCubic$ for the DeepONet
and $\resDONCubicLsq$ for least squares. A learned operator can only reproduce
what its training set contained.

\paragraph{Try this.}
\begin{enumerate}[leftmargin=*]
  \item Cut the training set to 100 functions and record the test error; the
    physics-informed DeepONet of the next section repeats the experiment with
    the PDE residual in the loss.
  \item Reduce the latent dimension from 64 to 8, 6 and 4. The family has six
    degrees of freedom; what happens below six?
  \item Add out-of-family forcings to the training set and test on similar
    shapes.
\end{enumerate}

\subsection{Physics-informed DeepONet (\texttt{07\_helmholtz\_pi\_deeponet})}
\label{sec:nb-pi-deeponet}

The DeepONet of the previous section needed 1,000 solutions, each of which would
cost a solver run in practice. Notebook~07 trains the same network, on the same
forcings, without any solutions: its loss is the residual term of
\eqref{eq:pino} plus a boundary term, with no data term,
\[
  \J = \frac{1}{N}\sum_{i=1}^{N}\qty[\frac{1}{N_r}\sum_{j}
  \qty(\Delta u_\theta + u_\theta - q^{(i)})^2(x_j, y_j)
  + \lambda_b\,\frac{1}{N_b}\sum_{j} u_\theta(x^b_j, y^b_j)^2],
  \qquad u_\theta = \G_\theta\qty(q^{(i)}),
\]
with $\lambda_b = 20$, $N = 32$ forcings per step, $N_r = 128$ random
collocation points per forcing and $N_b = 512$ boundary
points~\cite{wang2021pideeponet}. Training without solutions works because the
problem is well posed (Section~\ref{sec:nb-helmholtz-forward}): for each forcing
exactly one function makes both terms zero. The Laplacian is taken with respect
to the trunk inputs by nested automatic differentiation; the branch input is
just the vector of sensor values. The residual needs the forcing at the
collocation points, which here is evaluated from its formula; a cubic spline
through the sensor values reproduces these smooth forcings with a relative error
of $\resPIDONSplineErr$, far below the error of the network.

The mean test error is $\resPIDONMean$, with a maximum of $\resPIDONMax$, and the
notebook-04 problem is predicted with a relative error of
$\resPIDONOrig$: comparable to the data-driven DeepONet, but with no solution
data and with half as many forcings per step. Over three trainings the mean
error lies between $\resPIDONSeedMin$ and $\resPIDONSeedMax$, against
$\resDONSeedMin$ to $\resDONSeedMax$ for the DeepONet: the data-driven network
is slightly more accurate on average for every initialization tried. Each step evaluates
the residual, with second derivatives of the network, at 4,096 points; it takes
$\resPIDONStepMs$~ms, compared with $\resDONStepMs$~ms for the data-driven
network.

In a single forward pass, knowing the equation does not help outside the family.
With coefficients three times larger the mean error is $\resPIDONXThree$: the
operator is linear, but the network does not inherit that linearity, and its
$\tanh$ units saturate on the larger inputs. For the cubic forcing of the
previous section the error is $\resPIDONCubic$. What the residual does allow is
\emph{refinement}: minimizing it for the cubic forcing alone, starting from the
trained operator, for $\resPIDONRefineSteps$ steps (about $\resPIDONRefineTime$~s),
brings the error down to $\resPIDONCubicRefined$ (Section~\ref{sec:pino}). The refined
network has specialized to that one input: its mean error on the family's test
forcings rises to $\resPIDONFamilyRefined$. New kinds of forcing can
instead be added to the training set, again without solving for them.

\paragraph{Try this.}
\begin{enumerate}[leftmargin=*]
  \item Train this network and the data-driven DeepONet on only 100 forcings.
    Which degrades more? Then add the data term with those 100 solutions: this
    is the full loss \eqref{eq:pino}.
  \item Add $x^3$ to the polynomial basis (a seventh coefficient, no solutions
    needed), retrain, and test on the cubic forcing and on a localized bump.
  \item Impose the boundary condition exactly, as in
    Section~\ref{sec:nb-helmholtz-inverse}, and drop the boundary term.
\end{enumerate}

\subsection{Operator learning with FNO (\texttt{08\_helmholtz\_fno})}
\label{sec:nb-fno}

The last notebook learns the same operator, on the same test forcings, with a
Fourier neural operator~\cite{li2021}. Of the three networks it is the most
accurate on the grid it was trained on, but that accuracy does not transfer to
other grids. Each forcing $q$ and its solution $u$ are sampled on a
$32 \times 32$ grid.
\begin{itemize}[leftmargin=*]
  \item \textbf{Lifting.} The fields $(q/q_s, x, y)$, with $q_s$ the standard
    deviation of $q$ over the training set, are mapped pointwise to 32
    channels.
  \item \textbf{Fourier layers.} Four layers of the form
    \eqref{eq:fno-layer}--\eqref{eq:fno-kernel}, each keeping the 12
    lowest frequencies in each direction, with GELU activations. Along the
    first axis both signs are kept, $k_1 \in \{-12, \dots, 11\}$ (24 values);
    along the second, $k_2 \in \{0, \dots, 11\}$, because for a real field
    the modes with $k_2 < 0$ are complex conjugates of those with $k_2 > 0$. The channels are padded with zeros by 12.5\% on each side
    because they are not periodic: the coordinate channels alone jump from $+1$
    to $-1$ across the box (Section~\ref{sec:fno}).
  \item \textbf{Projection.} A pointwise network with 128 hidden units maps
    back to $u$: $\resFNOParams$ parameters in total, nearly all of them in the
    complex weights of the retained modes.
  \item \textbf{Training.} The relative $L^2$ error, the measure reported
    below, averaged over batches of 20 forcings, for 5,000 steps.
\end{itemize}
On the training grid the test error has a mean of $\resFNOMean$ and a maximum
of $\resFNOMax$, and the notebook-04 problem is predicted with a relative
error of $\resFNOOrig$. Figure~\ref{fig:hands-on-operators} compares the
three operators on that problem. The notebook then evaluates the same trained
network on other grids (Table~\ref{tab:superres}).

\begin{table}[htbp]
\centering
\begin{tabular}{@{}lcc@{}}
\toprule
\textbf{Evaluation grid} & \textbf{Mean relative $L^2$ error} & \textbf{Maximum relative $L^2$ error}\\
\midrule
$16 \times 16$ & $\resFNOResSixteenMean$ & $\resFNOResSixteenMax$\\
$32 \times 32$ (training) & $\resFNOResThirtyTwoMean$ & $\resFNOResThirtyTwoMax$\\
$64 \times 64$ & $\resFNOResSixtyFourMean$ & $\resFNOResSixtyFourMax$\\
$101 \times 101$ & $\resFNOResHundredOneMean$ & $\resFNOResHundredOneMax$\\
$128 \times 128$ & $\resFNOResHundredTwentyEightMean$ & $\resFNOResHundredTwentyEightMax$\\
\bottomrule
\end{tabular}
\caption{The FNO trained on $32 \times 32$ grids, evaluated on other
grids, over the 200 test forcings.}
\label{tab:superres}
\end{table}

As discretization invariance promises, the network runs on every grid, but it
is not accurate on all of them. On finer grids the error is about eight to
eleven times the training value. The $16 \times 16$ grid, padded to 20 points
per direction, cannot hold the 12 modes the layers were trained with; in runs
not included in the notebook, networks retrained with 6 or 8 modes brought its
error down to about 9\%, while the finer grids barely changed.

Why the finer grids lose accuracy is less clear. Two causes are discussed in the literature: the padded channels jump at
the edge of the box, and the Fourier coefficients of a field with a jump depend
on the grid; and the activations create frequencies that the training grid
cannot represent, which alias onto the retained modes, differently on each
grid~\cite{bartolucci2023}. Which cause dominates here is still open: padding
the input fields before the lifting, also tried outside the notebook, left the
gap as it was. Section~\ref{sec:fno} warned that
discretization invariance is a property of the architecture and that accuracy
on a new grid has to be checked; Table~\ref{tab:superres} is that check. It also
qualifies the comparison with the DeepONet, whose $\resDONMean$ is measured on a
$101 \times 101$ grid: asked for that grid, the FNO's mean error is
$\resFNOResHundredOneMean$.

Outside the training family, with coefficients three times larger, the FNO's
mean error grows to $\resFNOXThree$, about the same sevenfold growth as the
DeepONet's ($\resDONXThree$). On the cubic forcing it does far better than the
DeepONets: $\resFNOCubic$, compared with $\resDONCubic$. The reason is
unclear. One might guess that the true operator acts mode by mode in the
Fourier basis of the padded box, but it does not: this Dirichlet problem is
diagonal in the sine basis $\sin\bigl(m\pi(x+1)/2\bigr)\sin\bigl(n\pi(y+1)/2\bigr)$, with
eigenvalues $1 - (\pi/2)^2(m^2 + n^2)$, which a single Fourier layer cannot
represent. The FNO also sees the forcing at 1,024 grid points rather than 256
sensors.

\handsonfigure{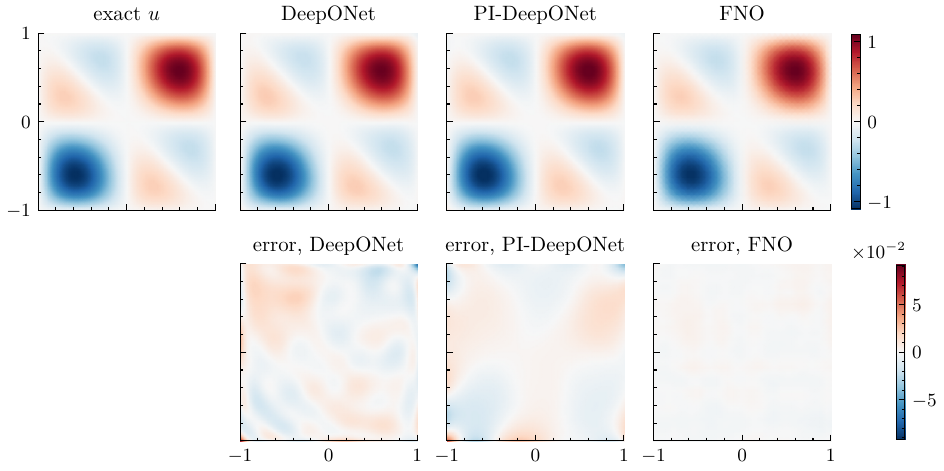}{The problem of notebook~04, never seen in training,
predicted by the three operator networks with one forward pass each. Top: exact
solution and predictions. Bottom: errors $u_\theta - u$, in the same colors and on a common scale. The
DeepONets are evaluated on a $101 \times 101$ grid, the FNO on its
$32 \times 32$ training grid.}{fig:hands-on-operators}

\paragraph{Try this.}
\begin{enumerate}[leftmargin=*]
  \item Train on a mix of $32 \times 32$ and $64 \times 64$ grids and rebuild
    Table~\ref{tab:superres}.
  \item Reduce the number of modes from 12 to 8 or 6 and rebuild
    Table~\ref{tab:superres}. Check that only the $16 \times 16$ grid
    benefits, then look for a change that helps the finer grids.
  \item Add a PDE residual computed with finite differences or spectral
    derivatives on the grid, which is the PINO loss \eqref{eq:pino}, and
    evaluate it on grids finer than the training data.
\end{enumerate}

\subsection{Comparing the three operator networks}

The DeepONet learned the operator from 1,000 solutions; the physics-informed
DeepONet learned it from the equation alone, at a higher cost per step; the FNO
was the most accurate on its training grid, but tied to it. None extrapolates
reliably outside its training family. In these runs the comparison is not
controlled. The networks differ in size, loss, input and training budget
(Table~\ref{tab:opcompare} and Figure~\ref{fig:hands-on-operator-errors}). The
mean errors were repeated over three initializations, and their ranges do not
overlap, so the ranking is not an accident of one run; the other numbers come
from one run each. A fair comparison, at equal
parameter count or equal training time, is a good closing exercise.

\handsonfigure{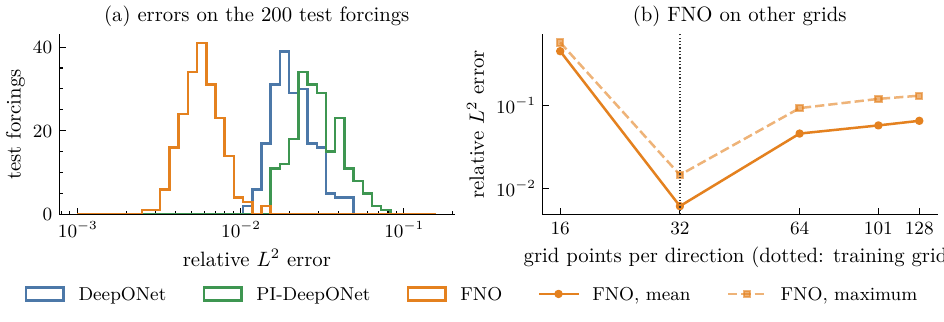}{(a) Relative $L^2$ errors of the three operator
networks on the 200 test forcings, from the first of three training runs of
each. (b) The FNO trained on
$32 \times 32$ grids, evaluated on other grids
(Table~\ref{tab:superres}).}{fig:hands-on-operator-errors}

\begin{table}[htbp]
\centering
\small
\begin{tabularx}{\linewidth}{@{}lYYY@{}}
\toprule
 & \textbf{DeepONet} & \textbf{PI-DeepONet} & \textbf{FNO}\\
\midrule
Parameters & 49,921 & 49,921 & $\resFNOParams$\\
Training & 20,000 steps $\times$ 64 forcings & 20,000 steps $\times$ 32 forcings & 5,000 steps $\times$ 20 forcings\\
Loss & Mean squared error at random points & Residual and boundary terms, no solutions & Relative $L^2$ error on the grid, the reported measure\\
Input & $q$ at 256 fixed sensors & $q$ at 256 fixed sensors & $q$, $x$ and $y$ on the $32 \times 32$ grid\\
Output & Any point $(x, y)$ & Any point $(x, y)$ & The grid\\
Mean test error & $\resDONMean$ & $\resPIDONMean$ & $\resFNOMean$ ($32 \times 32$)\\
\quad range over 3 runs & $\resDONSeedMin$--$\resDONSeedMax$ & $\resPIDONSeedMin$--$\resPIDONSeedMax$ & $\resFNOSeedMin$--$\resFNOSeedMax$\\
Mean test error, $101 \times 101$ & $\resDONMean$ & $\resPIDONMean$ & $\resFNOResHundredOneMean$\\
Maximum test error & $\resDONMax$ & $\resPIDONMax$ & $\resFNOMax$\\
Coefficients $\times 3$ & $\resDONXThree$ & $\resPIDONXThree$ & $\resFNOXThree$\\
Cubic forcing & $\resDONCubic$ & $\resPIDONCubic$ & $\resFNOCubic$\\
\bottomrule
\end{tabularx}
\caption{The three operator networks of
Sections~\ref{sec:nb-deeponet}--\ref{sec:nb-fno}, as trained in the notebooks.}
\label{tab:opcompare}
\end{table}

\section*{Software and Data Resources}
\addcontentsline{toc}{section}{Software and Data Resources}

These open-source codes and public datasets cover every method in the notes.
Each link was opened and checked in November 2026.

\subsection*{JAX companion material}
Several of the codes below (jaxpi, and the JAX backend of DeepXDE) are built on
JAX. These five links cover what is needed to read and modify them.
\begin{description}[leftmargin=1.5em,style=nextline,itemsep=0.5em]
  \item[JAX basics notebook] Introductory JAX notebook from the
    PredictiveIntelligenceLab TRIPODS Winter School 2022 practicum on
    supervised learning in function spaces. A practical first contact with
    JAX.\\
    {\raggedright\url{https://github.com/PredictiveIntelligenceLab/TRIPODS_Winter_School_2022/blob/main/JAX.ipynb}\par}
  \item[UvA deep learning tutorials] Phillip Lippe's tutorial notebooks for
    the University of Amsterdam deep learning courses, each in PyTorch and in
    JAX with Flax: from the JAX basics to complete training pipelines, with
    clear explanations throughout.\\
    \url{https://uvadlc-notebooks.readthedocs.io/en/latest/}
  \item[JAX documentation] Official documentation of JAX, a Python library for
    accelerator-oriented array computation and program transformation:
    automatic differentiation, just-in-time compilation and vectorization.\\
    \url{https://docs.jax.dev/en/latest/index.html}
  \item[Optax optimizers] Optimizer reference for Optax, the
    gradient-processing library for JAX, including SGD, Adam, AdamW, RMSProp
    and L-BFGS, the optimizers discussed in Section~5.3.\\
    \url{https://optax.readthedocs.io/en/latest/api/optimizers.html}
  \item[Flax documentation] Neural network library for JAX, with the
    simplified NNX API for defining and training models.\\
    \url{https://flax.readthedocs.io/en/stable/}
\end{description}

\subsection*{PINN implementations}
\begin{description}[leftmargin=1.5em,style=nextline,itemsep=0.5em]
  \item[DeepXDE] General library for PINNs and DeepONet, with TensorFlow,
    PyTorch, JAX and PaddlePaddle backends. A good first tool for
    trying the methods of Section~5.\\
    \url{https://github.com/lululxvi/deepxde}\\
    Documentation: \url{https://deepxde.readthedocs.io/}
  \item[PINNs] Original code of Raissi, Perdikaris and
    Karniadakis~\cite{raissi2019}. Archived; useful as a reference for the
    paper's examples.\\
    \url{https://github.com/maziarraissi/PINNs}
  \item[jaxpi] JAX codebase for PINNs with several architectures, training
    algorithms and benchmark examples.\\
    \url{https://github.com/PredictiveIntelligenceLab/jaxpi}
  \item[PINA] Framework built on PyTorch and Lightning for PINNs, neural
    operators and data-driven models.\\
    \url{https://github.com/mathLab/PINA}
  \item[NeuralPDE.jl] Julia library from SciML for solving differential
    equations with PINNs.\\
    \url{https://github.com/SciML/NeuralPDE.jl}\\
    Documentation: \url{https://docs.sciml.ai/NeuralPDE/stable/}
  \item[NVIDIA PhysicsNeMo] Industrial physics-ML framework, formerly Modulus.
    Includes FNO and many other architectures, with multi-GPU training.\\
    \url{https://github.com/NVIDIA/physicsnemo}\\
    Documentation: \url{https://docs.nvidia.com/physicsnemo/latest/}
  \item[PINNacle] Benchmark of PINN variants on 20 PDE cases. Useful for
    comparing loss-weighting and sampling strategies.\\
    \url{https://github.com/i207M/PINNacle}
\end{description}

\subsection*{FNO, DeepONet and PINO implementations}
\begin{description}[leftmargin=1.5em,style=nextline,itemsep=0.5em]
  \item[neuraloperator] PyTorch library for neural operators, including FNO
    and its variants. Maintained by the group that introduced FNO.\\
    \url{https://github.com/neuraloperator/neuraloperator}\\
    Documentation: \url{https://neuraloperator.github.io/dev/index.html}
  \item[fourier\_neural\_operator] Original code of the FNO
    paper~\cite{li2021}.\\
    \url{https://github.com/zongyi-li/fourier_neural_operator}
  \item[DeepONet] Code of the DeepONet paper~\cite{lu2021}. DeepXDE, listed
    above, is the maintained route to DeepONet.\\
    \url{https://github.com/lululxvi/deeponet}
  \item[deeponet-fno] Code and data for a side-by-side comparison of DeepONet
    and FNO on Burgers, Darcy and other problems.\\
    \url{https://github.com/lu-group/deeponet-fno}
  \item[Physics-informed DeepONets] DeepONet trained with a PDE residual
    penalty, the DeepONet counterpart of Section~6.7.\\
    \url{https://github.com/PredictiveIntelligenceLab/Physics-informed-DeepONets}
  \item[PINO] Code of the PINO paper~\cite{li2024}, including operator
    training and instance-wise fine-tuning.\\
    \url{https://github.com/NeuralOperator/PINO}
\end{description}

\subsection*{PDE data repositories}
\begin{description}[leftmargin=1.5em,style=nextline,itemsep=0.5em]
  \item[PDEBench] Benchmark datasets for advection, Burgers,
    diffusion-reaction, diffusion-sorption, Darcy flow, shallow water and
    compressible Navier--Stokes, with FNO, U-Net and PINN baselines.\\
    Code: \url{https://github.com/pdebench/PDEBench}\\
    Data: \url{https://doi.org/10.18419/DARUS-2986}
  \item[The Well] About 15~TB across 16 physics simulation datasets, hosted
    mostly on Hugging Face, with a common loader.\\
    \url{https://github.com/PolymathicAI/the_well}\\
    Documentation: \url{https://polymathic-ai.org/the_well/}
  \item[PDEArena] Codebase and data pipeline for benchmarking PDE surrogate
    models, mainly fluid problems.\\
    \url{https://github.com/pdearena/pdearena}
  \item[neuraloperator example data] A small Darcy flow example dataset ships
    with the \texttt{neuralop} library, convenient for first FNO experiments.\\
    \url{https://neuraloperator.github.io/dev/index.html}
  \item[Johns Hopkins Turbulence Databases] Multi-terabyte turbulence
    simulation datasets, queried from Python, Matlab, Fortran or C, through a
    web tool, or downloaded as HDF5 cutouts.\\
    \url{https://turbulence.idies.jhu.edu/}
\end{description}

\bibliographystyle{abbrvurl}
\bibliography{pbml}

\end{document}